\documentclass[sigconf]{acmart}

\AtBeginDocument{%
  }

\setcopyright{cc} % cc???  acmlicensed ?? 
\copyrightyear{2027}
\acmYear{2027}
\acmDOI{XXXXXXX.XXXXXXX}
\acmConference[KDD '27]{the 33rd ACM SIGKDD Conference on Knowledge Discovery and Data Mining}{August 2027}{San Jose, CA, USA}
\acmISBN{978-1-4503-XXXX-X/2018/06}
\usepackage{multirow}
\usepackage{siunitx}    % S 컬럼용
\usepackage{adjustbox}  % 테이블 크기 조절용

\usepackage{bm}         % Bold Math
\usepackage{bbm}        % Blackboard bold (Indicator function 등)
\usepackage{algorithm}
\usepackage{algpseudocode}

\usepackage{multicol}
\usepackage{enumitem}

\AtBeginDocument{%
  }

\begin{document}

%%%%%%%%%%%%%%%%%%%%% TITLE %%%%%%%%%%%%%%%%%%%%%%%%%%%%%%%%%%
\title{LEXICON: Making Factors Talk with Language-Grounded Anchors in Stock Return Prediction}
%%후보2
%\title{LEXICON: Making Factors Speak the Language of Finance in Stock Return Prediction}
% for Interpretable Cross-Sectional Stock Prediction

\author{Namhyoung Kim}
\affiliation{%
  \institution{Hanyang University}
  \city{Seoul}
  \country{Republic of Korea}
}
\orcid{0000-0003-4191-8830}
\email{x7jeon8gi@hanyang.ac.kr}
\settopmatter{authorsperrow=4}

\author{Jiwon Park}
\affiliation{%
  \institution{Hanyang University}
  \city{Seoul}
  \country{Republic of Korea}
}
\orcid{0009-0007-6289-3034}
\email{jiwonpark@hanyang.ac.kr}

\author{Yosep Na}
\affiliation{%
  \institution{Hanyang University}
  \city{Seoul}
  \country{Republic of Korea}
}
\orcid{0009-0004-4571-2383}
\email{skdytpq@hanyang.ac.kr}

\author{Jae Wook Song}
\authornote{Corresponding author.}
\affiliation{%
  \institution{Hanyang University}
  \city{Seoul}
  \country{Republic of Korea}
}
\orcid{0000-0001-6455-6524}
\email{jwsong@hanyang.ac.kr}

%%% 마지막 Prediction Model 연구 -> 향후 WTA 및 DFL로 연구 주제 전환

\renewcommand{\shortauthors}{Kim et al.}

\begin{abstract}

Modern neural architectures improve cross-sectional stock-return prediction, but their latent representations lack stable financial identities across stocks and dates. We propose \textbf{LEXICON}, an interpretable factor model in which prediction and explanation share one computation path. 
LEXICON comprises: \emph{(i) a frozen anchor dictionary} of atomic financial concepts, expressed as natural-language propositions tied to market states observable at prediction time and embedded by a frozen language model; \emph{(ii) a temporal--cross-sectional encoder} grounded using those observed states; and \emph{(iii) balanced Optimal Transport} that composes anchors into factors. Each learned factor composition defines the factor's financial meaning and provides the weights used to compute stock-specific loadings. The systematic score thus decomposes exactly into factor- and anchor-level contributions, with a bounded idiosyncratic alpha reported separately. 
On CSI~300 and S\&P~500, LEXICON attains the highest mean RankIC ($0.0773$ and $0.0128$, respectively) among 11 baselines, as well as the highest gross annualized return and Sharpe ratio in both markets. 
Semantic audits show that anchor alignments agree with observed market states, and ablations and inference-time audits support the predictive roles of state grounding, balanced composition, and anchor identity.

\end{abstract}

\begin{CCSXML}
<ccs2012>
   <concept>
       <concept_id>10010147.10010257.10010293.10010319</concept_id>
       <concept_desc>Computing methodologies~Learning latent representations</concept_desc>
       <concept_significance>500</concept_significance>
       </concept>
   <concept>
       <concept_id>10010405.10010455.10010460</concept_id>
       <concept_desc>Applied computing~Economics</concept_desc>
       <concept_significance>500</concept_significance>
       </concept>
   <concept>
       <concept_id>10010405.10010406.10010412.10011712</concept_id>
       <concept_desc>Applied computing~Business intelligence</concept_desc>
       <concept_significance>300</concept_significance>
       </concept>
 </ccs2012>
\end{CCSXML}

\ccsdesc[500]{Computing methodologies~Learning latent representations}
\ccsdesc[500]{Applied computing~Economics}
\ccsdesc[300]{Applied computing~Business intelligence}

\keywords{Stock Prediction, Semantic Representation, Optimal Transport, Interpretable Machine Learning}


%%%%%%%%%%%%%%%%%%%%%%%%%%%%%%%% ? %%%%%%%%%%%%%%%%%%%%%%%%%%%%


%%%%%%%%%%%%%%%%%%%%%%%%%%%%%%%% ? %%%%%%%%%%%%%%%%%%%%%%%%%%%%


\clearpage
\twocolumn
\setcounter{page}{1}

\maketitle

\section{Introduction}

\begin{figure}[t] 
    \centering
    \includegraphics[width=0.99 \linewidth]{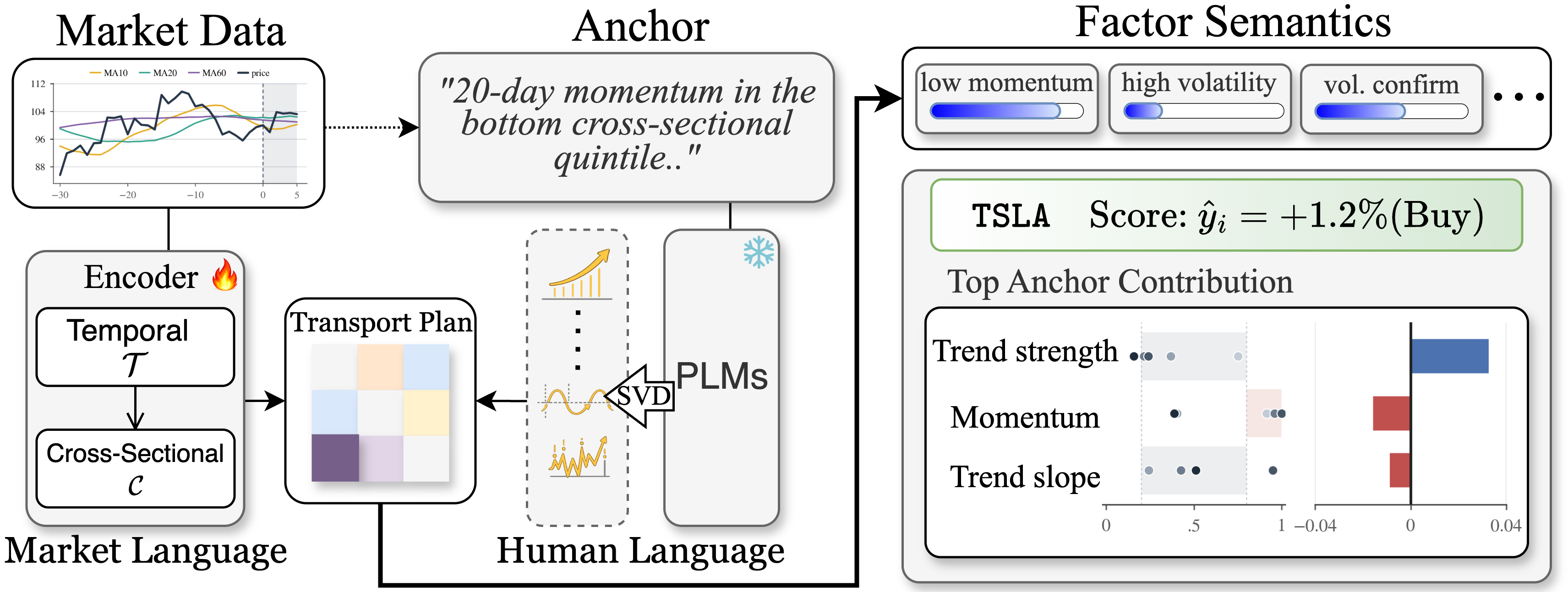} 
    \Description{Schematic of LEXICON. A price chart feeds a temporal and cross-sectional encoder. Natural-language anchor sentences, such as 20-day momentum in the bottom cross-sectional quintile, are embedded by a frozen language model and combined through a transport plan. The output panel shows a stock score with its three largest descriptor contributions drawn as signed bars next to the observed percentiles.}
    \caption{Overview of the LEXICON framework.}
    \label{fig:overall}
\end{figure}

When a portfolio manager asks why a stock was recommended, \emph{``momentum is strengthening''} or \emph{``volatility has entered a high regime''} is an actionable answer; \emph{``its representation moved in a certain latent direction''} is not.
This gap highlights a structural mismatch between the flexibility of modern return predictors and the stable financial semantics that interpretation demands.
Because cross-sectional return prediction suffers from low signal-to-noise ratios, complex inter-asset dependencies, and frequent regime shifts~\cite{gu2020empirical,zhang2025major,israel2020can}, the field has turned to machine learning models that capture nonlinear interactions and conditional factor structures~\cite{gu2020empirical,duan2022factorvae,li2024master,cao2024matcc,kim2025factorvqvae}.
Their latent coordinates, however, are not intrinsically tied to stable financial \emph{language} for explanation across stocks and dates~\cite{rudin2019stop}.
Conversely, classical factor models organize returns around named factors and additive return decompositions that naturally connect to portfolio construction~\cite{sharpe1964capital,fama1992cross,fama1993common,fama2015five}, yet their fixed factor vocabularies and linear specifications restrict the structures that can be learned from large-scale stock-characteristic data.
We view this as a translation problem in which the model must learn the market's statistical regularities while expressing them in the reusable language of finance (Figure~\ref{fig:overall}).
%This raises the question: \emph{Can a model learn factor structure from market data while expressing its predictions in a reusable financial language, such that the resulting explanations remain faithful to the forecast?}
%% 조금더 간략하게 핵심만
This raises a central question: \emph{Can a model learn factor structure from market data while explaining its predictions faithfully in a reusable financial language?}

Post-hoc methods such as LIME, SHAP, and Integrated Gradients attribute a fitted prediction to its input features~\cite{ribeiro2016should,lundberg2017unified,sundararajan2017axiomatic}, but do not make human-readable financial concepts part of the predictive computation.
Intrinsic approaches, including self-explaining networks and concept-based models~\cite{alvarez2018towards,koh2020concept,zarlenga2022concept}, do place concepts inside the predictor, yet they neither define a shared cross-sectional factor structure over those concepts nor decompose factor-level contributions exactly into concept-level contributions.
What is missing is a \emph{compositional factor language}: a fixed vocabulary of concepts tied to observable market states, over which each factor's semantic identity is learned as a distribution---fixing the units of meaning without fixing the factor structure.

A frozen pretrained language model (PLM) provides the semantic space in which such a vocabulary can live.
PLMs embed natural-language descriptions into a shared space where related propositions lie close together~\cite{reimers2019sentence,devlin2018bert}, and language-guided representation learning shows that such embeddings can supervise representations in other modalities~\cite{radford2021learning,liang2024lg,liang2025towards}.
%Freezing the PLM turns this space into a common semantic reference: concept descriptions embedded once remain comparable across all stocks and dates, so the units of meaning stay fixed while the factor structure is learned.
Freezing the PLM turns this space into a common semantic reference, allowing concept descriptions embedded once to remain comparable across all stocks and dates while the factor structure is learned.
We propose \textbf{LEXICON} (\textbf{L}anguage-\textbf{EX}pressive \textbf{I}nterpretable \textbf{CO}ncept \textbf{N}etwork),\footnote{Code is available at \url{https://github.com/finxlab/lexicon}.} a factor model in which the systematic factor component and its attribution share a single computation path.

LEXICON consists of three tightly coupled components.
\textbf{(1) Frozen anchor dictionary.}
Each anchor is an atomic financial concept expressed as a short natural-language proposition tied to a market state observable at prediction time and embedded using the frozen PLM.
The resulting dictionary provides a fixed semantic interface for comparisons across stocks and dates.
\textbf{(2) Grounded temporal--cross-sectional encoder.}
A temporal and cross-sectional encoder maps each stock into the anchor space and is trained to distinguish the observable low, neutral, and high states within each supervised family, such as 20-day momentum. 
The stock--anchor similarities used for grounding also enter the factor loadings after cross-sectional standardization.
\textbf{(3) Factor semantics via Optimal Transport.}
LEXICON learns the semantic identity of each factor as a balanced Optimal Transport composition of the anchors~\cite{kantorovitch1958translocation,cuturi2013sinkhorn}.
The same composition defines the factor's financial meaning and aggregates a stock's anchor alignments into its factor loading.
The factor's date-specific latent value multiplies this loading to produce the factor contribution. Because the loading is linear in the anchors, the contribution decomposes exactly over them.
Every prediction therefore decomposes into named factor contributions traceable to their atomic anchors, plus an idiosyncratic alpha that is bounded by design and reported separately.

Our main contributions are summarized as follows:
\begin{itemize}[leftmargin=*]
    \item \textbf{Observable-state grounding.}
    We ground stock representations in a frozen PLM anchor space using family-wise states observable at prediction time, without manually annotated concept labels.

    \item \textbf{Optimal Transport factor semantics.}
    Balanced Optimal Transport learns anchor compositions to define factor semantics and construct stock-specific loadings from stock--anchor alignments.

    \item \textbf{Exact contribution accounting.}
    Systematic predictions decompose exactly into factor- and anchor-level contributions, with a bounded idiosyncratic alpha reported separately.

    \item \textbf{Predictive and interpretive evaluation.}
    LEXICON achieves the highest RankIC on CSI~300 and S\&P~500 alongside the highest annualized return and Sharpe ratio. %, and we audit its explanation behavior at ungrounded horizons and under inference-time interventions.
    The explanation behavior of LEXICON is audited at horizons that receive no grounding supervision and under inference-time interventions.
\end{itemize}

\section{Related Work}

\subsection{Cross-Sectional Prediction and Factor-Structured Models}
Classical asset-pricing models explain returns through named factors and factor loadings, yielding an additive structure compatible with portfolio construction and risk reporting~\cite{sharpe1964capital,fama1992cross,fama1993common,fama2015five}.
Machine learning asset pricing extends this framework by learning nonlinear return functions and latent factors from high-dimensional characteristics~\cite{gu2020empirical,gu2021autoencoder}.
Recent latent-factor models learn conditional, graph-structured, or discrete factor representations~\cite{duan2022factorvae,duan2025factorgcl,kim2025factorvqvae}, while cross-sectional sequence architectures model temporal dynamics and inter-stock relations~\cite{yoo2021accurate,li2024master,cao2024matcc}.
Although these models improve predictive flexibility, their factors remain defined by statistical role rather than by semantic identities that persist across stocks and dates.
LEXICON retains a learned factor structure while defining each factor's semantic identity as a distribution over a frozen anchor dictionary.

\subsection{Discrete Representations and Concept-Based Interpretability}
Vector quantization maps continuous representations to recurring units from a finite codebook~\cite{van2017neural} and has been applied to latent financial factors~\cite{kim2026vector}.
Discreteness alone, however, does not make a code semantically meaningful or guarantee that a label attached to it reflects the prediction process.
Concept bottleneck and self-explaining models instead place human-interpretable concepts inside the predictor~\cite{koh2020concept,zarlenga2022concept,alvarez2018towards}, but typically require concept supervision or do not construct reusable cross-sectional factors from those concepts.
LEXICON fixes a vocabulary of observable atomic states while learning soft factor compositions over it, yielding exact factor- and anchor-level decompositions of the systematic component.

\subsection{Language Grounding and Optimal Transport}
PLMs provide a semantic geometry for natural-language descriptions~\cite{reimers2019sentence}.
Contrastive image--text objectives align visual representations to text embeddings~\cite{radford2021learning}, and recent work uses language embeddings to shape discrete codebooks so that learned units inherit textual semantics~\cite{liang2024lg,liang2025towards}.
Entropy-regularized Optimal Transport provides a differentiable mechanism for constructing balanced couplings~\cite{cuturi2013sinkhorn} and has been used to align embedding spaces~\cite{alvarez2018gromov}.
LEXICON differs from these usages in three ways.
The language space is frozen rather than co-trained, grounding targets are derived from observable market states rather than manually paired annotations, and the Optimal Transport coupling constructs the anchor compositions that define factor semantics and enter the factor-loading computation, rather than serving as an auxiliary alignment loss.

% =========================
% Preliminaries
% =========================
\section{Preliminaries}

\subsection{Task and Interpretability Requirements}
On each trading date $t$, we observe a cross-section of $N_t$ stocks. Stock $i$ is represented by a trailing feature window $x_{i,t}\in\mathbb{R}^{L\times C}$, where $L$ is the lookback length and $C$ is the feature dimension. Let $r_{i,t+1:t+H}$ denote its $H$-day forward return. We use the date-wise rank-normalized return as the training target:
\begin{equation}
    y_{i,t} = \operatorname{CSRankNorm}_t \left( r_{i,t+1:t+H} \right),
    \label{eq:rank_target}
\end{equation}
where $\operatorname{CSRankNorm}_t$ denotes Qlib's date-wise cross-sectional rank normalization~\cite{yang2020qlib}.

LEXICON predicts the same-date cross-sectional score using
\begin{equation}
    \hat{y}_{i,t} =\alpha_{i,t} + \frac{1}{\sqrt{K}}\boldsymbol{\beta}_{i,t}^{\top}\boldsymbol{\lambda}_t
    =
    \alpha_{i,t} +  \sum_{k=1}^{K}c_{i,k,t},
    \quad
    c_{i,k,t} = \frac{1}{\sqrt{K}}\beta_{i,k,t}\lambda_{k,t},
    \label{eq:factor_score}
\end{equation}
where $K$ is the number of factors, $\beta_{i,k,t}$ is the stock-specific factor loading, $\lambda_{k,t}$ is the date-$t$ value of factor $k$ inferred from a shared market representation (Section~\ref{sec:prediction_accounting}), and $\alpha_{i,t}$ is the stock-specific idiosyncratic component. The $1/\sqrt{K}$ scaling stabilizes the aggregate scale across $K$. 
Each forward pass processes one complete cross-section, and all cross-sectional quantities introduced below are computed within date.

% We require the predictor to expose (i) a finite set of named units shared across stocks and dates, (ii) an explicit rule composing those units into factor loadings and contributions, and (iii) human-readable financial semantics for those units. The systematic contributions must sum exactly to $\hat{y}_{i,t}-\alpha_{i,t}$ through the actual prediction path.
We require the predictor to provide (i) a finite vocabulary of human-readable financial concepts shared across stocks and dates, (ii) a compositional definition of each factor over this vocabulary, and (iii) an exact decomposition of systematic factor contributions into concept-level contributions through the actual prediction path, such that $\sum_{k=1}^{K}c_{i,k,t}=\hat{y}_{i,t}-\alpha_{i,t}$.

\subsection{Balanced Entropy-Regularized Optimal Transport}
Given marginals $a\in\Delta^M$ and $\mu\in\Delta^K$, an affinity matrix $\Gamma\in\mathbb{R}^{M\times K}$, and $\varepsilon>0$, entropy-regularized Optimal Transport in the Kantorovich formulation seeks
\begin{equation}
    \begin{split}
        \Pi^\star
        &=
        \arg\max_{\Pi\in\mathcal{U}(a,\mu)}
        \left\{ \langle\Pi,\Gamma\rangle+\varepsilon H(\Pi)  \right\}, \\
        \mathcal{U}(a,\mu)
        &=
        \left\{\Pi\geq 0: \Pi\mathbf{1}_K=a,\; \Pi^\top\mathbf{1}_M=\mu \right\},
    \end{split}
    \label{eq:balanced_ot}
\end{equation}
where $H(\Pi)=-\sum_{m,k}\Pi_{m,k}\log\Pi_{m,k}$. This is the standard entropy-regularized Kantorovich problem written in affinity-maximization form, equivalently with transport cost matrix $-\Gamma$~\cite{kantorovitch1958translocation,cuturi2013sinkhorn}. A Kantorovich coupling may split the mass of a single source atom across multiple targets, while $\varepsilon$ controls the concentration of the resulting coupling. Sinkhorn iterations compute $\Pi^\star$ through alternating row and column scaling. In LEXICON, the two marginal constraints enforce the prescribed anchor masses and factor capacities, yielding the balanced compositions used in Section~\ref{sec:factor_composition}.

% =========================
% Method
% =========================
\section{LEXICON}
\label{sec:lexicon}

\begin{figure*}[t]
    \centering
    \includegraphics[width=\textwidth]{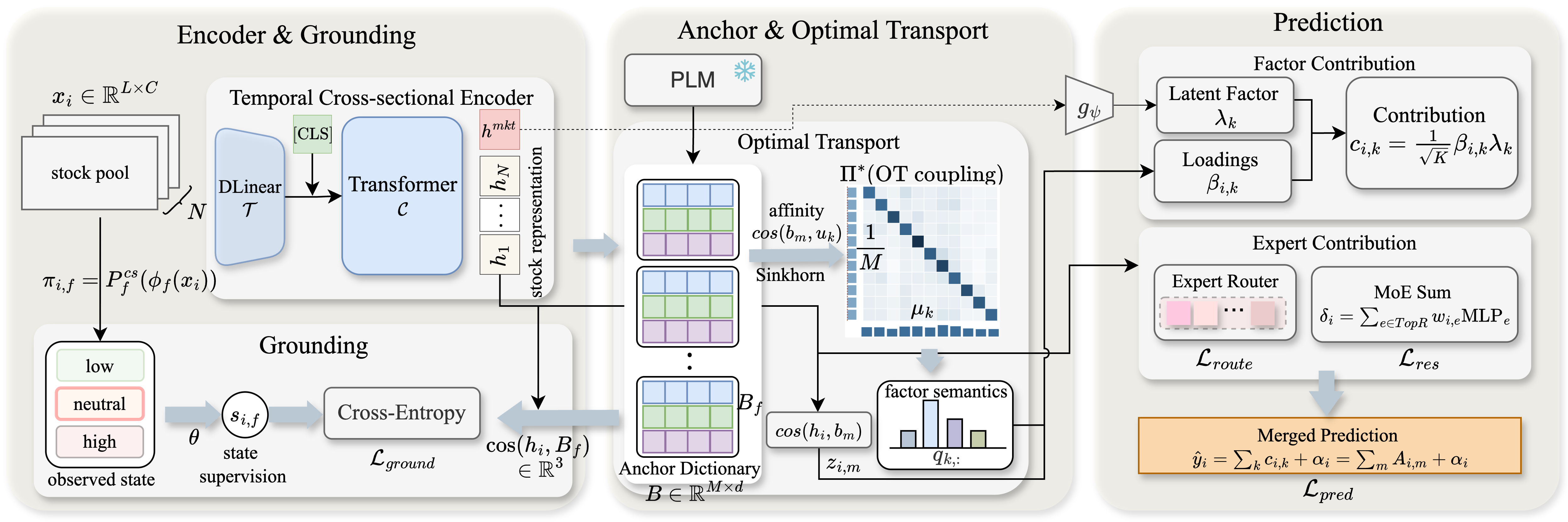}
    \Description{Three-part architecture diagram. Left, a temporal encoder and a cross-sectional Transformer map stock features to stock representations and a market representation, with a grounding loss against the frozen anchors. Middle, optimal transport between the frozen anchors and learned factor slots yields factor compositions. Right, the compositions and the stock-anchor alignments give loadings, which multiply latent factors to give factor contributions, and a mixture-of-experts branch adds a bounded alpha to form the prediction.}
    \caption{Architecture of LEXICON.
    \emph{Left}: a temporal encoder and a $[\mathrm{CLS}]$-augmented cross-sectional Transformer produce stock representations, trained to identify each supervised family's observed state in the frozen anchor space, and a shared market representation.
    \emph{Middle}: balanced Optimal Transport composes the frozen anchors into factor semantics under a uniform anchor marginal and a learned factor marginal.
    \emph{Right}: the same compositions turn stock--anchor alignments into loadings, whose products with latent factors give factor contributions. A bounded idiosyncratic alpha completes the exact decomposition.}
    \label{fig:architecture}
\end{figure*}

Figure~\ref{fig:architecture} presents the computation path of LEXICON. With the date index omitted, the encoders map each stock's temporal history and same-date cross-sectional context to a stock representation $h_i$ and a shared market representation $h^{\mathrm{mkt}}$ (Section~\ref{sec:grounded_encoder}). Comparing each $h_i$ with the frozen anchor basis $B$ (Section~\ref{sec:anchor_dictionary}) and standardizing the similarities across stocks gives the stock--anchor alignments $z_{i,m}$. Balanced Optimal Transport defines each factor's financial meaning as a distribution $q_{k,:}$ over anchors (Section~\ref{sec:factor_composition}), which is shared across all stocks and dates after training and converts the alignments into factor loadings $\beta_{i,k}$. A head on $h^{\mathrm{mkt}}$ produces the date-specific latent factors $\lambda_k$, and their products with the loadings yield contributions that decompose exactly over anchors (Section~\ref{sec:prediction_accounting}). Their sum combines with an idiosyncratic alpha $\alpha_i$ from the Mixture-of-Experts branch (Section~\ref{sec:residual_objective}) to form the prediction $\hat{y}_i=\sum_{k}\beta_{i,k}\lambda_k/\sqrt{K}+\alpha_i$.
Table~\ref{tab:quantities} marks each quantity as fixed, learned, or computed.

\begin{table}[t]
\centering
\caption{Quantities on the computation path, marked as fixed before training, learned and shared across all stocks and dates, or computed per stock and date in the forward pass.}
\label{tab:quantities}
\footnotesize
\begin{tabular}{@{}ll@{}}
\toprule
Quantity & Status \\
\midrule
Anchor basis $B$ and hyperparameters & Fixed \\
Encoders $\mathcal{T}$ and $\mathcal{C}$ & Learned \\
Representations $h_i$, $h^{\mathrm{mkt}}$ and alignments $z_{i,m}$ & Computed \\
Factor queries $u_k$, marginal $\mu$, and compositions $q_{k,:}$ & Learned \\
Loadings $\beta_{i,k}$ & Computed \\
Latent-factor head $g_\psi$ & Learned \\
Latent factors $\lambda_k$ and contributions $c_{i,k}$, $A_{i,m}$ & Computed \\
Router, experts $\mathrm{MLP}_e$, and scale $\gamma_\alpha$ & Learned \\
Idiosyncratic alpha $\alpha_i$ and prediction $\hat{y}_i$ & Computed \\
\bottomrule
\end{tabular}
\end{table}

\subsection{Frozen Anchor Dictionary}
\label{sec:anchor_dictionary}

Let $\mathcal{F}$ denote a set of descriptor--horizon families, where each family $f\in\mathcal{F}$ represents one financial descriptor at one horizon, such as 20-day momentum, 10-day realized volatility, or 20-day price--volume confirmation. Each family specifies a deterministic scalar observable $\phi_f:\mathbb{R}^{L\times C}\rightarrow\mathbb{R}$, so that $\phi_f(x_{i,t})$ is the corresponding value for stock $i$ on date $t$, computed using only information available at prediction time. Let $\mathcal{S}=\{\mathrm{low},\mathrm{neutral},\mathrm{high}\}$ denote the ordinal state set. We define one anchor for every family--state pair:
\begin{equation}
    \mathcal{D}
    =
    \mathcal{F}\times\mathcal{S},
    \quad
    M
    =
    |\mathcal{D}|
    =
    3|\mathcal{F}|,
    \label{eq:anchor_dictionary}
\end{equation}
where $M$ is the total number of anchors. Our dictionary contains 11 descriptors over five horizons, giving $|\mathcal{F}|=55$ families and $M=165$ anchors. To determine each stock's observed state within a family, let $P^{\mathrm{cs}}_{f,t}$ denote the empirical percentile map of observable $f$ over the same-date cross-section, with ties assigned their average percentile. We compute
\begin{equation}
    \pi_{i,f,t}
    =
    P^{\mathrm{cs}}_{f,t}
    \left(
    \phi_f(x_{i,t})
    \right),
    \quad
    s_{i,f,t}
    =
    \begin{cases}
        \mathrm{low},     & \pi_{i,f,t}\leq\theta, \\
        \mathrm{neutral}, & \theta<\pi_{i,f,t}<1-\theta, \\
        \mathrm{high},    & \pi_{i,f,t}\geq1-\theta,
    \end{cases}
    \label{eq:anchor_state}
\end{equation}
where $0<\theta<1/2$.
Each anchor is a short natural-language proposition describing the descriptor, horizon, and state of its family--state pair in Eq.~\eqref{eq:anchor_dictionary}.
For example, with $\theta=0.2$, the high-state anchor of the 20-day momentum family can be verbalized as \emph{``The stock's 20-day trailing momentum is in the top cross-sectional quintile on the current date.''} The anchors describe observable states without prespecifying whether those states are favorable. Their signed contributions are learned through the factor model.

A frozen PLM embeds a canonical proposition and a training rewording for each anchor. An uncentered SVD fitted to these raw embeddings first projects them to $d$ dimensions. In the projected space, each anchor combines a state-specific contrast within its family with a language-derived direction shared by the family. The shared direction keeps descriptors and horizons distinguishable while preserving the differences among the three states of a family. The resulting anchors form the semantic basis
$B=[b_1^\top;\allowbreak\ldots;\allowbreak b_M^\top]\in\mathbb{R}^{M\times d}$.
The complete anchor inventory and compiler are provided in Appendices~\ref{app:anchor_inventory} and~\ref{app:anchor_compiler}. Once constructed, $B$ remains frozen, and the PLM is not used during prediction.

\subsection{Grounded Temporal--Cross-Sectional Encoder}
\label{sec:grounded_encoder}

Because each forward pass processes one complete cross-section, we fix a date $t$, write $N=N_t$, and omit the date index throughout the remainder of Section~\ref{sec:lexicon}. A temporal encoder $\mathcal{T}$ first maps each stock's trailing feature window to a fixed-dimensional representation. A cross-sectional encoder $\mathcal{C}$ then prepends a learnable $[\mathrm{CLS}]$ token and jointly contextualizes all stocks:
\begin{equation}
    \begin{split}
        h_i^{\mathrm{tmp}}
        &=
        \mathcal{T}(x_i), \\
        \left(
        h^{\mathrm{mkt}},
        h_1,\ldots,h_N
        \right)
        &=
        \mathcal{C}
        \left(
        [\mathrm{CLS};\,
        h_1^{\mathrm{tmp}};\ldots;
        h_N^{\mathrm{tmp}}]
        \right).
    \end{split}
    \label{eq:market_encoder}
\end{equation}
We implement $\mathcal{T}$ using DLinear~\cite{zeng2023transformers}, which decomposes each feature sequence into trend and seasonal components, applies linear projections along the temporal dimension, and mixes the resulting features into $h_i^{\mathrm{tmp}}$. The cross-sectional encoder $\mathcal{C}$ is a Transformer~\cite{vaswani2017attention} without stock-position encodings. Its stock outputs are therefore permutation equivariant, while its $[\mathrm{CLS}]$ output is permutation invariant. We use $h_i \in \mathbb{R}^d$ as the contextualized representation of stock $i$ and $h^{\mathrm{mkt}} \in \mathbb{R}^d$ as the shared representation of the same-date market.

Because both grounding and the construction of factor semantics compare representations in the anchor space, all subsequent semantic comparisons use the stabilized cosine similarity
\begin{equation}
    \operatorname{cos}(v,v')
    =
    \frac{
    v^\top v'
    }{
    \max(\lVert v\rVert_2,\epsilon_{\mathrm{n}})
    \max(\lVert v'\rVert_2,\epsilon_{\mathrm{n}})
    }.
    \label{eq:cosine}
\end{equation}
We ground each stock representation by requiring it to distinguish the observable states within each supervised family. Let $\mathcal{F}_{\mathrm{g}}\subseteq\mathcal{F}$ denote the families used for direct grounding supervision. 
For each $f\in\mathcal{F}_{\mathrm{g}}$, let $B_f\in\mathbb{R}^{3\times d}$ denote the submatrix of $B$ containing the \mbox{low-,} \mbox{neutral-,} and high-state anchor embeddings of family $f$, ordered as in $\mathcal{S}$. 
The three cosine similarities between $h_i$ and the rows of $B_f$ serve as the classification scores for family $f$, with the observed state $s_{i,f}$ of Eq.~\eqref{eq:anchor_state} as the target. 
The grounding objective is
\begin{equation}
    \mathcal{L}_{\mathrm{ground}}
    =
    \frac{1}{N|\mathcal{F}_{\mathrm{g}}|}
    \sum_{i=1}^{N}
    \sum_{f\in\mathcal{F}_{\mathrm{g}}}
    \operatorname{CrossEntropy}\left(\operatorname{cos}(h_i,B_f),\, s_{i,f}\right),
    \label{eq:grounding_loss}
\end{equation}
where $\operatorname{cos}(h_i,B_f)\in\mathbb{R}^{3}$ contains the cosine similarities with the \mbox{low-,} \mbox{neutral-,} and high-state anchors, respectively. 
%Thus, the encoder identifies the observed state separately within each supervised family. 
Because the anchor embeddings are frozen, the grounding loss updates only the temporal and cross-sectional encoders. 
Families outside $\mathcal{F}_{\mathrm{g}}$ remain in the factor and prediction paths but receive no direct grounding supervision. These ungrounded families are used for the state-agreement audit in Section~\ref{sec:interpretability}.

%%%%%%% Optimal Transport %%%%%%%%%%%%
\subsection{Anchor Compositions for Factor Semantics}
\label{sec:factor_composition}

We instantiate the balanced Optimal Transport problem in Eq.~\eqref{eq:balanced_ot} with the $M$ anchors as source atoms and $K$ target atoms, which we call factor slots. Slot $k$ is the $k$th column of the coupling and carries no financial meaning until it receives its anchor composition. Accordingly, $\Pi_{m,k}$ represents the mass transported from anchor $m$ to factor slot $k$.
Each factor slot $k$ has a learnable query $u_k\in\mathbb{R}^{d}$ that scores its affinity with every anchor:
\begin{equation}
    \Gamma_{m,k}=\frac{\operatorname{cos}(b_m,u_k)}{\tau_{\mathrm{aff}}},
    \label{eq:factor_affinity}
\end{equation}
where $\tau_{\mathrm{aff}}$ is a fixed temperature.
The query $u_k$ determines which anchors factor slot $k$ prefers, but is neither its semantic representation nor its date-specific value.

Substituting $\Gamma$ into Eq.~\eqref{eq:balanced_ot} with the uniform anchor marginal $a_m=1/M$, which gives every anchor the same source mass, and a learned positive factor marginal $\mu$ with $\sum_k\mu_k=1$, we obtain a coupling that satisfies
\begin{equation}
    \sum_{k=1}^{K}\Pi^\star_{m,k}=\frac{1}{M}, \quad \sum_{m=1}^{M}\Pi^\star_{m,k}=\mu_k.
    \label{eq:ot_marginals}
\end{equation}
The row constraint preserves each anchor's prescribed mass, while the column constraint assigns factor slot $k$ the learned capacity $\mu_k$.
The parameterization and lower bound of $\mu$ are provided in Appendix~\ref{app:factor_marginal}.

Normalizing each column of the coupling gives the corresponding distribution over anchors:
\begin{equation}
    q_{k,m}=\frac{\Pi^\star_{m,k}}{\mu_k}, \quad \sum_{m=1}^{M}q_{k,m}=1.
    \label{eq:factor_composition}
\end{equation}
The resulting $q_{k,:}$ defines the financial semantics of factor $k$, with its highest-mass anchors providing the factor description. Because the coupling depends only on the frozen anchors and the global parameters $u$ and $\mu$, Sinkhorn is recomputed as these parameters are updated during training. After training, the resulting coupling and anchor compositions are fixed and shared across all stocks and dates. The complete composition is used below to construct stock-specific factor loadings.

%%%%%%%%%%%%%%%%%
\subsection{Factor Loadings, Latent Factors, and Exact Decomposition}
\label{sec:prediction_accounting}
For each anchor $m$, we standardize the similarities $\operatorname{cos}(h_i,b_m)$ across the current cross-section and denote the resulting stock--anchor alignments by $z_{i,m}$ (Appendix~\ref{app:normalization}). The factor loading of stock $i$ on factor $k$ is then
\begin{equation}
    \beta_{i,k}=\frac{\sum_{m=1}^{M}q_{k,m}z_{i,m}}{\sigma_k},
    \label{eq:factor_exposure}
\end{equation}
where $\sigma_k$ is the stabilized cross-sectional standard deviation of $\sum_m q_{k,m}z_{i,m}$. Thus, the same composition that defines factor $k$'s financial semantics also aggregates stock--anchor alignments into its stock-specific loading.

A two-layer MLP maps the $[\mathrm{CLS}]$ market representation to the date-specific latent factors:
\begin{equation}
    \boldsymbol{\lambda}=g_{\psi}(h^{\mathrm{mkt}}), \quad c_{i,k}=\frac{1}{\sqrt{K}}\beta_{i,k}\lambda_k.
    \label{eq:factor_contribution}
\end{equation}
Here, $\lambda_k$ is latent factor $k$ on the current date, and $c_{i,k}$ is its contribution to the prediction of stock $i$. The $k$th output of $g_\psi$ is paired directly with the corresponding factor loading $\beta_{i,k}$, without an intervening factor rotation or an external factor input. The factor contributions are scaled by $1/\sqrt{K}$ to stabilize the scale of their aggregate as $K$ varies. The systematic component of the prediction is therefore $\sum_k c_{i,k}$.

Substituting the factor loading in Eq.~\eqref{eq:factor_exposure} into the factor contribution in Eq.~\eqref{eq:factor_contribution} and exchanging the order of summation gives the exact anchor-level decomposition:
\begin{equation}
    A_{i,m}=z_{i,m}\sum_{k=1}^{K}\frac{q_{k,m}\lambda_k}{\sqrt{K}\sigma_k}, \quad \sum_{k=1}^{K}c_{i,k}=\sum_{m=1}^{M}A_{i,m}.
    \label{eq:factor_anchor_accounting}
\end{equation}
Here, $A_{i,m}$ aggregates the contribution of anchor $m$ across all factors to stock $i$'s systematic prediction.
%%%
This equality follows directly from the forward computation and does not imply a causal effect on realized returns.

%%%%%%%%%%%%
\subsection{Bounded Idiosyncratic Alpha and Training Objective}
\label{sec:residual_objective}

The named factor path is restricted to the frozen anchor vocabulary. To capture additional stock-specific variation that is not assigned a financial-language interpretation, we use a separate sparse Mixture-of-Experts branch~\cite{shazeer2017outrageously}. 
Let $\bar{h}$ and $\sigma_h$ denote the cross-sectional mean and element-wise standard deviation of $\{h_i\}_{i=1}^{N}$. The branch input for stock $i$ is
\begin{equation}
    \xi_i=[h_i;\bar{h};\sigma_h].
    \label{eq:residual_input}
\end{equation}

A noisy top-$R$ router assigns each stock to at most $R$ of $E$ scalar-output MLP experts $\mathrm{MLP}_1,\ldots,\mathrm{MLP}_E$:
\begin{equation}
    \delta_i=\sum_{e=1}^{E}w_{i,e}\,\mathrm{MLP}_e(\xi_i), \quad w_{i,e}\geq0, \quad \sum_{e=1}^{E}w_{i,e}=1, \quad \lVert w_i\rVert_0\leq R.
    \label{eq:residual_moe}
\end{equation}
Routing noise is applied only during training. We bound and center the residual within the current cross-section:
\begin{equation}
    \alpha_i
    =
    \gamma_\alpha
    \left[
    \tanh(\delta_i)
    -
    \frac{1}{N}\sum_{j=1}^{N}\tanh(\delta_j)
    \right],
    \quad
    0<\gamma_\alpha<c_\alpha.
    \label{eq:residual}
\end{equation}
Here, $\gamma_\alpha$ is a learned residual scale, and $c_\alpha>0$ is a fixed hyperparameter that upper-bounds it. Thus, $\sum_i\alpha_i=0$ and $|\alpha_i|<2c_\alpha$.
The resulting $\alpha_i$ serves as a separate residual outside the named factor decomposition.
%We report $\alpha_i$ separately as an unnamed idiosyncratic alpha, without imposing orthogonality to the named factor component.

Combining the systematic and residual components gives
\begin{equation}
    \hat{y}_i=\sum_{k=1}^{K}c_{i,k}+\alpha_i=\sum_{m=1}^{M}A_{i,m}+\alpha_i.
    \label{eq:prediction_decomposition}
\end{equation}
The training objective is
\begin{equation}
    \mathcal{L}
    =
    \lambda_{\mathrm{pred}}\mathcal{L}_{\mathrm{pred}}
    +
    \lambda_{\mathrm{ground}}\mathcal{L}_{\mathrm{ground}}
    +
    \lambda_{\mathrm{res}}\mathcal{L}_{\mathrm{res}}
    +
    \lambda_{\mathrm{route}}\mathcal{L}_{\mathrm{route}},
    \label{eq:training_objective}
\end{equation}
where $\mathcal{L}_{\mathrm{pred}}$ is the date-wise MSE between cross-sectionally centered predictions and targets, $\mathcal{L}_{\mathrm{res}}=N^{-1}\sum_i\alpha_i^2$ penalizes residual magnitude, and $\mathcal{L}_{\mathrm{route}}$ balances expert importance and routing load~\cite{shazeer2017outrageously}.
All learned quantities in Table~\ref{tab:quantities} are trained end-to-end, while the anchor dictionary remains frozen.

For each stock-date, LEXICON exposes its factor- and anchor-level contributions, the corresponding factor loadings, and the date-specific latent factors. 
%Because the anchor dictionary and the factor compositions are fixed after training and shared across all stocks and dates, these quantities are expressed in a common financial-language reference across the panel.
Within a fitted model, the frozen dictionary and shared factor compositions provide a common financial-language reference for factor identities and anchor attributions across stock-dates. 
The idiosyncratic alpha is reported separately and carries no semantics.

\section{Experiments}

We evaluate LEXICON on the CSI~300 and S\&P~500 through predictive and economic performance, sensitivity analyses, ablations and controls, and interpretability evidence. All results use the 2022--2024 out-of-sample period, with identical preprocessing, data splits, and evaluation protocols across predictive baselines.

% \paragraph{Research Questions.} Our empirical evaluation answers four core questions:
% \begin{itemize}[leftmargin=*]
%     \item \textbf{RQ1 (Predictive \& Economic Performance):} 
%     How effectively does LEXICON outperform competitive neural and factor-model baselines in cross-sectional ranking and portfolio yield?
%     \item \textbf{RQ2 (Ablation \& Hyperparameter Robustness):} 
%     How significantly do individual components---grounding, balanced OT, and the alpha branch---contribute to overall performance, and how robust is LEXICON to hyperparameter choices?
%     \item \textbf{RQ3 (Explanation Validity):} 
%     Do prediction-path anchor alignments generalize to ungrounded horizons, and does the named decomposition genuinely drive the ranking signal over the residual alpha branch?
%     \item \textbf{RQ4 (Functional Mechanism of OT):} 
%     Does the balanced-OT composition actively participate in the forward prediction path rather than serving merely as a training-time regularizer?
% \end{itemize}

\paragraph{Research Questions.} We address four questions:
\begin{itemize}[leftmargin=*]
    \item \textbf{RQ1 (Predictive and economic performance):} Does LEXICON improve cross-sectional ranking accuracy and portfolio outcomes over competitive neural and factor-model baselines?
    \item \textbf{RQ2 (Robustness and component contribution):} How sensitive is LEXICON to hyperparameter choices, and which components are necessary for this performance?
    \item \textbf{RQ3 (Explanation validity):} Do prediction-path anchor alignments agree with observed states at horizons that receive no grounding supervision, and is the ranking signal concentrated in the named decomposition rather than the alpha branch?
    \item \textbf{RQ4 (Mechanism of OT):} Does the balanced-OT composition operate in the forward prediction path, or does it act only as a training-time regularizer?
\end{itemize}

% We evaluate LEXICON on two major equity markets: 
% In addition to predictive accuracy, we assess \emph{intrinsic interpretability} from a reusable discrete vocabulary anchored to human financial concepts.
% Unless stated otherwise, all results are strictly out-of-sample (2022--2024) under identical preprocessing and splits.

% \paragraph{Research Questions.}
% Our experiments address:
% \begin{itemize}
%     \item \textbf{RQ1 (Performance).}
%     Does LEXICON improve ranking accuracy and portfolio outcomes over strong baselines?

%     \item \textbf{RQ2 (Robustness).}
%     How sensitive is LEXICON to $K$, $\lambda_{\mathrm{OT}}$, and the concept vocabulary?
    
%     \item \textbf{RQ3 (Ablation of core modules).}
%     What is the contribution of (i) Vector quantization, (ii) OT anchoring, and (iii) the factor-structured prediction?

%     \item \textbf{RQ4 (Interpretability).}
%     Do codes show measurable OT alignment and coherent text translations beyond factor-only explanations?
% \end{itemize}

\subsection{Experimental Setting}
\label{sec:exp_setting}

\subsubsection{Datasets and Protocol}

We conduct experiments on the CSI~300 and S\&P~500 universes using Qlib~\cite{yang2020qlib}. Model inputs consist of the \texttt{Alpha158} feature set with a lookback window of $L=20$ trading days. Letting $p_{i,t}$ denote the closing price of stock $i$ on date $t$, the raw prediction target is $r_{i,t}=p_{i,t+5}/p_{i,t+1}-1$.

We use chronological splits of 2009--2019 for training, 2020--2021 for validation, and 2022--2024 for testing. 
Features are normalized using the training-fitted \texttt{RobustZScoreNorm}, with missing values handled by \texttt{Fillna}. Labels used for training and validation are normalized within each date using \texttt{CSRankNorm}.
Both universes use Qlib's point-in-time index constituents, and Appendix~\ref{app:data_handling} details the treatment of corporate actions, delistings, and missing prices.
%Universe construction, per-split cross-section statistics, and the composition of the 158 input characteristics are detailed in Appendix~\ref{app:dataset}.

\subsubsection{Baselines}

% We compare LEXICON with competitive baselines spanning major design paradigms in cross-sectional return prediction:
% \begin{itemize}[leftmargin=*]
%     \item \textbf{Feature-based predictors}: XGBoost~\cite{chen2016xgboost}, Transformer~\cite{vaswani2017attention}, iTransformer~\cite{liu2023itransformer}, and GAT~\cite{velivckovic2017graph}, applied directly to \texttt{Alpha158} features.
%     \item \textbf{Latent-factor models}: CAE~\cite{gu2021autoencoder}, FactorVAE~\cite{duan2022factorvae}, FactorVQVAE~\cite{kim2025factorvqvae}, and FactorGCL~\cite{duan2025factorgcl}, which learn latent factor representations.
%     \item \textbf{Financial deep-learning architectures}: DTML~\cite{yoo2021accurate}, MASTER~\cite{li2024master}, and MATCC~\cite{cao2024matcc}, recent methods tailored for stock prediction.
% \end{itemize}

Baselines span three groups: \emph{feature-based predictors} (XGBoost~\cite{chen2016xgboost}, Transformer~\cite{vaswani2017attention}, iTransformer~\cite{liu2023itransformer}, and GAT~\cite{velivckovic2017graph}); \emph{latent-factor models} (CAE~\cite{gu2021autoencoder}, FactorVAE~\cite{duan2022factorvae}, FactorVQVAE~\cite{kim2025factorvqvae}, and FactorGCL~\cite{duan2025factorgcl}); and \emph{stock-prediction architectures} (DTML~\cite{yoo2021accurate}, MASTER~\cite{li2024master}, and MATCC~\cite{cao2024matcc}). All methods use identical splits and preprocessing, with hyperparameters selected on the validation set.

\subsubsection{Evaluation Metrics}
We evaluate predictive ranking and portfolio performance. At each prediction date $t$, we average the cross-sectional percentile ranks of the five seed predictions and select the top $10\%$ of stocks to form an equal-weight long-only portfolio. 
A new portfolio is formed each trading day, entered at the close of $t+1$, and liquidated at the close of $t+5$. The daily strategy return averages the returns of all concurrently active formation-date portfolios. 
The same protocol is applied to every model and market, and all portfolio results are reported gross of transaction costs. Appendix~\ref{app:metrics} provides formal metric and portfolio definitions and reports turnover, net-of-cost results, and trading restrictions.
% Sensitivity analyses consider raw versus percentile-rank ensembles and $5\%$ versus $10\%$ portfolio tails.

Reported metrics include:
\begin{itemize}[leftmargin=*]
    \item \textbf{RankIC}: Average daily Spearman correlation between predicted and realized returns.
    \item \textbf{RankICIR}: Mean RankIC divided by its across-day standard deviation.
    \item \textbf{AR}: Annualized gross portfolio return.
    \item \textbf{MDD}: Maximum peak-to-trough drawdown magnitude.
    \item \textbf{Sharpe}: Annualized gross Sharpe ratio.
    \item \textbf{WinRate}: Fraction of days with positive portfolio return.
\end{itemize}

\subsubsection{Implementation Details}
LEXICON is implemented in PyTorch~\cite{paszke2019pytorch} on a single RTX~3090. We train five seeds for each model. Predictive metrics are averaged across seeds, while portfolio results use the percentile-rank ensemble described above. The anchor dictionary contains $M{=}165$ anchors ($55$ families from eleven descriptors over five horizons, with three states each), embedded by a frozen financial sentence encoder\footnote{\texttt{FinLang/finance-embeddings-investopedia}. A general-purpose encoder is compared in Section~\ref{sec:ablation}.} and projected to $d{=}128$ dimensions (Appendix~\ref{app:anchor_compiler}). The model maps \texttt{Alpha158} sequences of length $L{=}20$ to five-day forward-return scores via a DLinear temporal encoder and one cross-sectional attention layer, producing $d{=}128$-dimensional representations. We use $K{=}128$ factors for S\&P\,500 and $K{=}512$ for CSI\,300, with $30$ Sinkhorn iterations, a factor-marginal floor parameter of $0.08$, and a $1/\sqrt{K}$ contribution scale. The alpha branch uses a sparse mixture-of-experts with scale cap $c_\alpha{=}0.03$ (eight experts with top-$4$ for S\&P\,500 and two experts with top-$1$ for CSI\,300). Training uses AdamW~\cite{loshchilov2017decoupled} with early stopping on validation loss. The loss weights are $1.0$ (prediction), $\lambda_{\mathrm{ground}}{=}0.1$/$0.05$ (S\&P\,500/CSI\,300), $\lambda_{\mathrm{res}}{=}5{\times}10^{-4}$, and $\lambda_{\mathrm{route}}{=}10^{-3}$.

\begin{table*}[!ht]
\centering
\caption{Predictive-ranking and gross fixed-holding portfolio performance on CSI\,300 and S\&P\,500.}
\label{tab:main-flip}
\resizebox{\textwidth}{!}{%
\footnotesize
\begin{tabular}{l|cccccc|cccccc}
\toprule
& \multicolumn{6}{c|}{\textbf{CSI 300}} & \multicolumn{6}{c}{\textbf{S\&P 500}} \\
\cmidrule(lr){2-7} \cmidrule(lr){8-13}
Model & RankIC$\uparrow$ & RankICIR$\uparrow$ & AR$\uparrow$ & MDD$\downarrow$ & Sharpe$\uparrow$ & WinRate$\uparrow$ & RankIC$\uparrow$ & RankICIR$\uparrow$ & AR$\uparrow$ & MDD$\downarrow$ & Sharpe$\uparrow$ & WinRate$\uparrow$ \\
\midrule
XGB & 0.0558 & 0.3817 & 0.0926 & 0.2617 & 0.5286 & 0.4681 & \underline{0.0085} & \underline{0.0773} & 0.0869 & \textbf{0.1885} & 0.4959 & 0.5007 \\
Transformer & 0.0633 & 0.3941 & 0.1174 & 0.2598 & 0.6722 & 0.4931 & 0.0063 & 0.0515 & 0.0905 & 0.2043 & 0.5275 & 0.5207 \\
iTransformer & 0.0556 & 0.3831 & 0.1225 & 0.2190 & 0.7173 & 0.4848 & $-0.0031$ & $-0.0276$ & 0.0311 & 0.2681 & 0.2521 & 0.5033 \\
GAT & 0.0617 & 0.3653 & 0.0505 & 0.3047 & 0.3269 & 0.4751 & 0.0010 & 0.0071 & 0.0463 & 0.2319 & 0.3096 & 0.4967 \\
CAE & 0.0520 & 0.3266 & 0.0784 & 0.2649 & 0.4731 & 0.4806 & 0.0042 & 0.0367 & 0.0659 & 0.2032 & 0.4427 & 0.5220 \\
FactorVAE & \underline{0.0741} & \textbf{0.4443} & 0.1767 & \textbf{0.1948} & \underline{1.0019} & \underline{0.5000} & 0.0040 & 0.0302 & 0.0521 & 0.2464 & 0.3625 & 0.5140 \\
FactorVQVAE & 0.0659 & 0.3926 & 0.1058 & \underline{0.1949} & 0.6855 & 0.4848 & $-0.0010$ & $-0.0075$ & 0.0471 & 0.2513 & 0.3336 & 0.5207 \\
FactorGCL & 0.0586 & 0.3484 & 0.1294 & 0.2619 & 0.6621 & 0.4931 & 0.0076 & 0.0564 & 0.0678 & \underline{0.2014} & 0.4246 & \underline{0.5314} \\
DTML & 0.0736 & 0.4258 & 0.1773 & 0.2638 & 0.8400 & 0.4931 & 0.0058 & 0.0459 & \underline{0.1050} & 0.2471 & \underline{0.5967} & 0.5260 \\
MASTER & 0.0646 & 0.3829 & 0.1504 & 0.2456 & 0.8138 & 0.4931 & 0.0070 & 0.0519 & 0.0701 & 0.2427 & 0.4241 & 0.5274 \\
MATCC & 0.0629 & 0.3689 & \underline{0.1811} & 0.2445 & 0.9330 & 0.4834 & 0.0015 & 0.0099 & 0.0640 & 0.2109 & 0.4448 & 0.5234 \\
\midrule
\textbf{LEXICON} & \textbf{0.0773} & \underline{0.4326} & \textbf{0.2021} & 0.2658 & \textbf{1.0119} & \textbf{0.5042} & \textbf{0.0128} & \textbf{0.0783} & \textbf{0.1055} & 0.2016 & \textbf{0.6185} & \textbf{0.5327} \\
\bottomrule
\end{tabular}%
}
\vspace{0.1cm}
\parbox{\textwidth}{\footnotesize \textit{Note:} \textbf{Best} and \underline{second best} per column. All metrics use the 2022--2024 test period. RankIC and RankICIR are averaged across five seeds. Portfolio metrics use the five-seed percentile-rank ensemble and an equal-weight top-decile long-only portfolio formed daily, entered at the close of $t+1$, and exited at the close of $t+5$. Returns from concurrently active formation-date portfolios are averaged each day. Portfolio results are gross of transaction costs and contain 722 daily observations for CSI\,300 and 749 for S\&P\,500.}
\end{table*}

\subsection{Main Results}

\begin{figure}[!t]
    \centering
    \includegraphics[width=\linewidth]{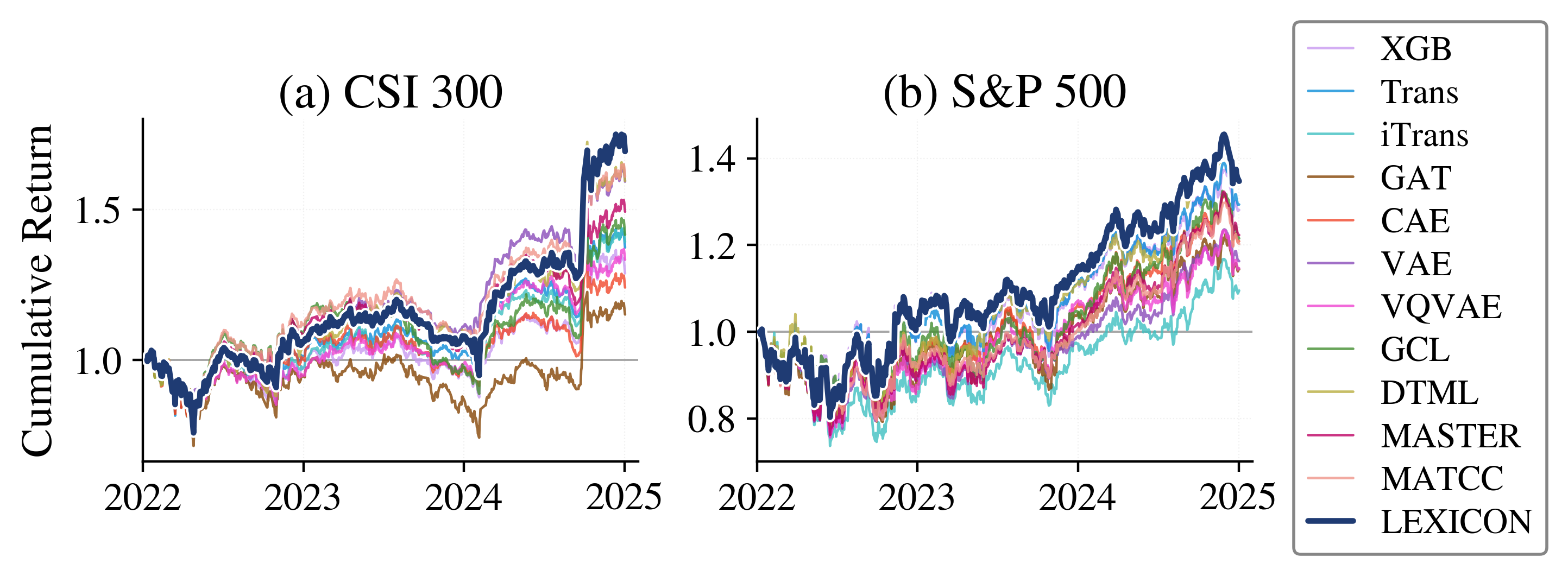}
    \Description{Two line charts of cumulative return from 2022 to 2024 for LEXICON and eleven baselines, one for CSI 300 and one for S\&P 500. The LEXICON curve ends highest in both panels.}
    \caption{Cumulative gross returns of equal-weight top-decile long-only portfolios on (a)~CSI~300 and (b)~S\&P~500 over 2022--2024. Signals use the five-seed percentile-rank ensemble. Portfolios are formed daily, entered at the close of $t+1$, and exited at the close of $t+5$, with concurrently active portfolio returns averaged each day. LEXICON is highlighted.}
    \label{fig:topk}
\end{figure}

Table~\ref{tab:main-flip} summarizes out-of-sample predictive-ranking and portfolio performance, while Figure~\ref{fig:topk} shows cumulative gross portfolio returns. LEXICON achieves the highest RankIC on both markets ($0.0773$ on CSI~300 and $0.0128$ on S\&P~500), with RankICIR leading on S\&P~500 and ranking second on CSI~300 ($0.4326$ vs.\ $0.4443$ for FactorVAE).
Under the fixed-holding protocol, LEXICON attains the highest gross annualized return, Sharpe ratio, and win rate on both markets. On CSI~300, it achieves an annualized return of $20.21\%$ and a Sharpe ratio of $1.012$, compared with the strongest respective baselines, MATCC at $18.11\%$ and FactorVAE at $1.002$. On S\&P~500, LEXICON records the highest point estimates at $10.55\%$ and $0.619$, narrowly exceeding DTML at $10.50\%$ and $0.597$. The advantage is concentrated in return and risk-adjusted performance rather than drawdown, for which FactorVAE and XGB rank first on CSI~300 and S\&P~500, respectively.
%% 통계분석.. 흠..
One-sided tests of paired daily RankIC differences with Newey--West HAC standard errors indicate that LEXICON's ranking advantage on CSI~300 is statistically significant against 9 of 11 baselines at $p<0.05$. The differences against FactorVAE ($p=0.247$) and DTML ($p=0.267$) are not significant.
On S\&P~500, where absolute RankIC levels are smaller, LEXICON attains the highest point estimate, though most pairwise differences are not statistically separable (Appendix~\ref{app:significance}).
%%%

%%% Sensitivity
\subsection{Sensitivity Analysis}
\begin{figure}[!t]
    \centering
    \includegraphics[width=\linewidth]{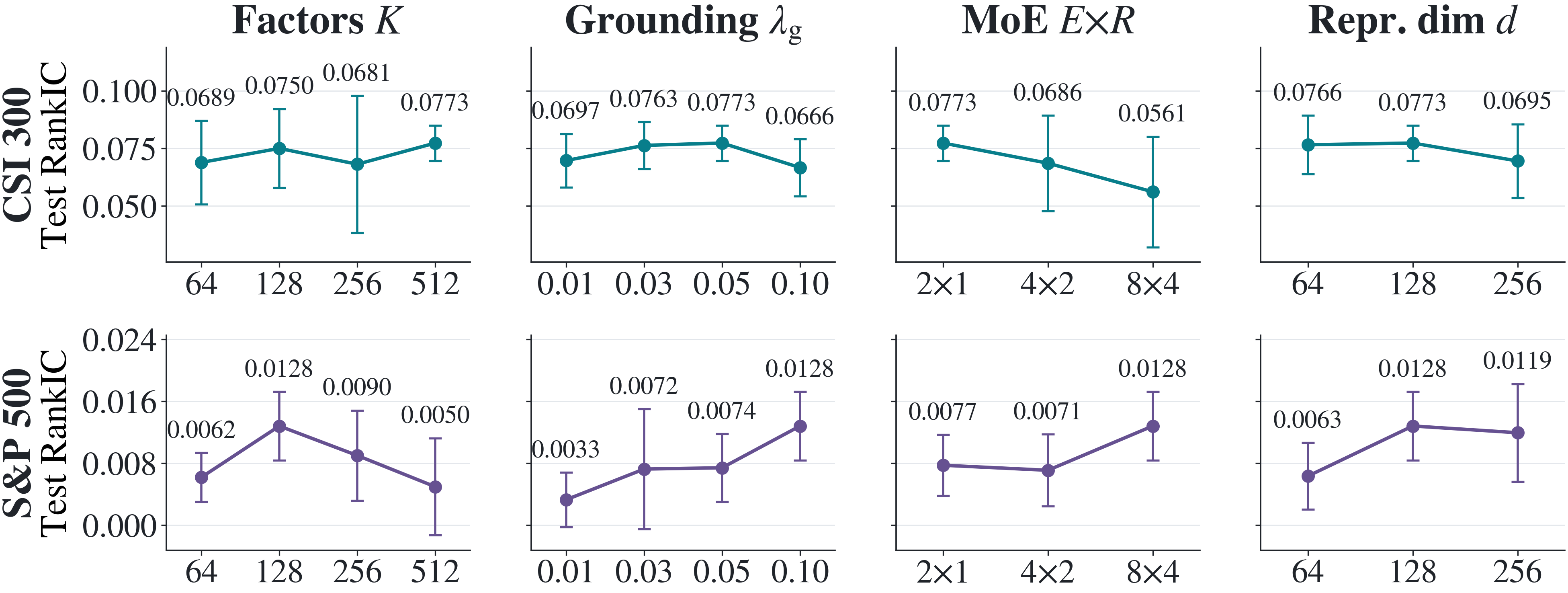}
    \Description{Eight line plots of test RankIC with error bars, four for each market, varying the number of factors, the grounding weight, the mixture-of-experts configuration, and the representation dimension. The main configuration has the highest value in every panel.}
    \caption{Sensitivity of test RankIC (mean over five seeds, $\pm1$ std) on CSI~300 (top) and S\&P~500 (bottom) to the number of factors $K$, grounding weight $\lambda_{\mathrm{ground}}$, residual mixture-of-experts configuration $E{\times}R$, and representation dimension $d$.}
    \label{fig:sensitivity}
\end{figure}

Figure~\ref{fig:sensitivity} varies four hyperparameters around the per-market main configuration.
\emph{The number of factors $K$ is market dependent.} CSI~300, where the cross-sectional signal is stronger, peaks at $K{=}512$, whereas the S\&P~500 favors $K{=}128$ and degrades at larger $K$. More factor slots help where the signal supports them and overfit where it is thin.
%% 
% The gap between $K{=}128$ ($0.0750$) and $K{=}512$ ($0.0773$) on CSI~300 lies within seed variability, and the effective rank of the $K{=}512$ factor bank is only $39.9$ (Section~\ref{sec:interpretability}). $K$ thus acts as a capacity ceiling on the number of anchor compositions rather than a count of realized factors, which also explains why $K$ may exceed the dictionary size $M$.
%
\emph{Grounding prefers a moderate weight.} CSI~300 peaks at $0.05$ and falls at $0.10$, while S\&P~500 is worst at $0.01$ and keeps improving up to $0.10$, so a stronger grounding signal helps more where the raw signal is weaker.
\emph{Residual capacity trades off against the named path.} CSI~300 is best with the smallest residual ($2{\times}1$) and drops sharply at $8{\times}4$, whereas S\&P~500 benefits from the larger one. A minimal residual suffices on CSI~300, although removing the branch entirely still degrades training (Section~\ref{sec:interpretability}).
\emph{The representation dimension is stable.} Both markets peak at $d{=}128$.
Across all four axes the main configuration sits at or near the optimum and RankIC varies smoothly.

\subsection{Ablation and Control Studies}
\label{sec:ablation}

\begin{table}[!t]
\centering
\caption{Component ablation of LEXICON (test RankIC). The upper block presents component ablations, while the lower block controls the language-derived anchor basis and, in the final row, replaces the anchored path itself.}
\label{tab:ablation}
\footnotesize
\begin{tabular}{lcc}
    \toprule
    Variant & CSI\,300 & S\&P\,500 \\
    \midrule
    \textbf{LEXICON} & \textbf{0.0773} & \textbf{0.0128} \\
    \midrule
    \quad w/o grounding loss                  & 0.0672 & 0.0049 \\
    \quad w/ permuted state assignments       & 0.0630 & 0.0086 \\
    \quad w/o balanced OT (softmax)           & 0.0699 & 0.0060 \\
    \quad w/ uniform factor marginal         & 0.0733 & 0.0065 \\
    \quad w/ one factor per anchor ($K{=}165$) & 0.0685 & 0.0053 \\
    \quad w/o MoE residual (single MLP)       & 0.0523 & 0.0079 \\
    \midrule
    \quad w/ random anchors (frozen)          & 0.0730 & 0.0048 \\
    \quad w/ trainable random-init anchors    & 0.0705 & 0.0081 \\
    \quad w/ general-purpose encoder         & 0.0547 & 0.0094 \\
    \quad w/ shuffled anchor sentences       & 0.0731 & 0.0042 \\
    \quad w/ unconstrained latent factors      & 0.0505 & 0.0045 \\
    \bottomrule
    \end{tabular}
\end{table}

\paragraph{Component ablations.}
Table~\ref{tab:ablation} shows that removing or modifying components of LEXICON degrades test RankIC across both markets.
Removing the grounding objective drops S\&P~500 RankIC from $0.0128$ to $0.0049$, indicating that anchor-state alignment aids forecasting beyond interpretability.
Permuting state assignments \{low, neutral, high\} reduces CSI~300 RankIC to $0.0630$, suggesting that anchors rely on proper state alignment rather than serving as a static basis.
Replacing balanced coupling with independent softmax over anchors for each factor lowers RankIC to $0.0699$ on CSI~300 and $0.0060$ on S\&P~500, highlighting the contribution of marginal constraints in Eq.~\eqref{eq:balanced_ot}.
Keeping Optimal Transport but fixing every factor's marginal to $1/K$ gives $0.0733$ and $0.0065$, between the softmax variant and the full model. Using each anchor as its own factor, with no learned composition, gives $0.0685$ and $0.0053$.
Replacing the sparse Mixture-of-Experts residual with a single MLP induces the largest upper-block drop on CSI~300 from $0.0773$ to $0.0523$, implying that conditional routing shapes the training path despite small inference effects (Section~\ref{sec:interpretability}).

\paragraph{Anchor basis controls.}
In the lower block, random frozen anchors yield $0.0730$ on CSI~300 and $0.0048$ on S\&P~500.
On S\&P~500, random anchors perform comparably to omitting grounding ($0.0049$), indicating that structural bottlenecking without language semantics yields no gain and ruling out a purely generic regularization effect.
This market asymmetry indicates a higher utility of language priors in markets where raw signals are thinner.
Making the random anchors trainable gives $0.0705$ and $0.0081$, below LEXICON in both markets.
Re-embedding the identical 165-anchor dictionary with a general-purpose sentence encoder (\texttt{all-MiniLM-L6-v2}) lowers RankIC to $0.0547$ on CSI~300 and $0.0094$ on S\&P~500.
Shuffling the anchor sentences across anchors, which keeps the set and geometry of their embeddings but leaves no anchor with its own sentence, lowers RankIC to $0.0731$ and $0.0042$, the level of the frozen random anchors.
In the last row, replacing the anchored path with $K$ freely learned factor vectors achieves $0.0505$ on CSI~300 and $0.0045$ on S\&P~500, showing that freely learned factors do not substitute for the frozen language prior.

\paragraph{Feature-recombination controls.}
To confirm that LEXICON's performance advantage stems from continuous alignment rather than simple feature recombination, we evaluate Ridge and LightGBM~\cite{ke2017lightgbm} baselines trained directly on the anchor observables, the state indicators, and the full 158 features.
These feature-level baselines reach at most $0.0542$ on CSI~300 and $0.0083$ on S\&P~500, which LEXICON exceeds by 43\% and 54\%.
Because discrete state indicators yield the weakest performance, at most $0.0346$ and $0.0057$, the advantage appears to derive from learned continuous alignments rather than discrete anchor labels alone.

\subsection{Explanation Audits}
\label{sec:interpretability}

\paragraph{State agreement at ungrounded horizons.}
\begin{figure}[!t]
  \centering
  \includegraphics[width=\columnwidth]{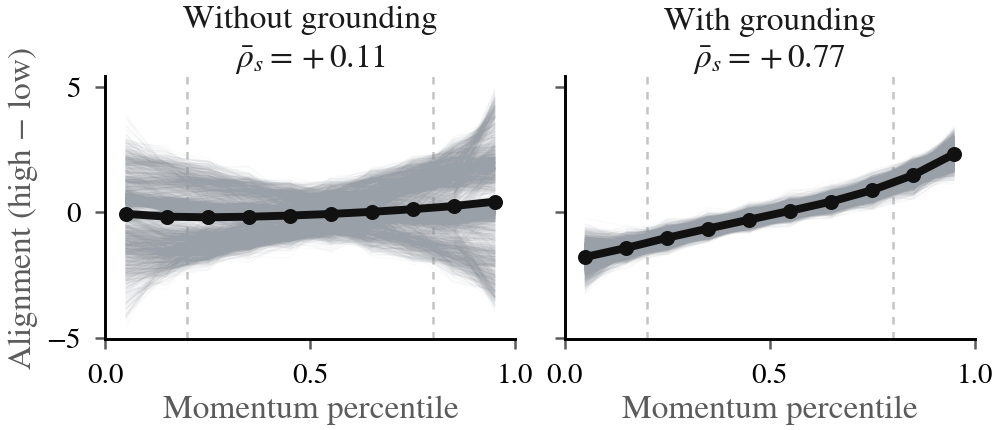}
  \Description{Two panels plotting the high-minus-low alignment against the observed percentile. Without the grounding loss the mean curve is nearly flat, and with the grounding loss it increases with the percentile.}
  \caption{High-minus-low alignment for the ungrounded 30-session momentum family versus the observed percentile (S\&P~500), for models trained without (left) and with (right) the grounding loss. Faint curves are per-date profiles over five seeds and the bold curve is their mean.}
  \label{fig:grounding}
\end{figure}

The 5- and 30-session families receive no grounding supervision, so we test whether their high-minus-low alignment differences separate top versus bottom quintiles of observed characteristics.
Because each audited observable is correlated with the same descriptor at adjacent supervised horizons, we remove from the alignment difference, within each date, its linear fit on the observed percentiles of that descriptor at those horizons. 
%The conditional AUROC remains consistently above chance across all four market--horizon settings ($0.521$--$0.555$, raw AUROC: $0.612$--$0.787$).
Conditional AUROC ranges from $0.521$ to $0.555$ across the four market--horizon settings (Table~\ref{tab:semantic-audit}), compared with raw AUROC values of $0.612$--$0.787$, and all four 95\% confidence intervals lie above $0.5$. Under the same audit, models trained without grounding, with random anchors, or with permuted states reach conditional values of $0.47$--$0.52$ and raw values of at most $0.54$.
Figure~\ref{fig:grounding} illustrates the 30-session momentum family, where applying the grounding loss to the supervised horizons shifts a nearly flat relation ($\bar{\rho}_s{=}{+}0.11$) toward a monotonic one ($\bar{\rho}_s{=}{+}0.77$).
Appendix~\ref{app:interpretability-audit} details the protocol and a raw-path counterfactual audit.

\begin{table}[!t]
    \centering
    \caption{State agreement at ungrounded horizons. Adj.\ is the AUROC of the adjacent supervised observables alone.}
    \label{tab:semantic-audit}
    \footnotesize
    \begin{tabular}{llccc}
        \toprule
        Market & Horizon & Raw & Adj. & Cond.\ [95\% CI] \\
        \midrule
        S\&P\,500 & 5  & 0.710 & 0.898 & 0.535 [0.528, 0.542] \\
        S\&P\,500 & 30 & 0.787 & 0.973 & 0.555 [0.548, 0.562] \\
        CSI\,300  & 5  & 0.612 & 0.901 & 0.521 [0.508, 0.541] \\
        CSI\,300  & 30 & 0.665 & 0.972 & 0.536 [0.519, 0.555] \\
        \bottomrule
    \end{tabular}
\end{table}

\paragraph{Recurring factor meanings.}
We test whether separately trained models learn factors with the same meaning. A factor's dominant descriptor is the one whose 15 anchors receive the largest total weight in its composition $q_{k,:}$. We match the factors of two models one-to-one by composition cosine with the Hungarian algorithm and report the share of matched pairs with the same dominant descriptor, using the same models at random initialization as the reference. Across the 10 seed pairs, training raises this share from $59\%$ to $85\%$ on CSI~300 and from $55\%$ to $81\%$ on S\&P~500, against $59\%$ and $48\%$ with shuffled anchor sentences and $55\%$ and $30\%$ with frozen random anchors. Between the two markets, where each S\&P~500 factor is matched to a distinct CSI~300 factor over 25 seed combinations, it rises from $71\%$ to $94\%$. Between models trained on 2009--2014 and on 2015--2019 (25 pairs), it rises from $59\%$ to $78\%$ on CSI~300 and from $55\%$ to $73\%$ on S\&P~500.

\paragraph{Neutralizing high-contribution anchors.}
An anchor may accurately reflect an observable market state yet contribute little to the prediction. For each stock and date, we set the alignments $z_{i,m}$ of the 10 anchors with the largest $|A_{i,m}|$ to their cross-sectional mean of zero and recompute the prediction with all parameters of the five trained models frozen. Test RankIC falls from $0.0773$ to $0.0730$ on CSI~300 in all five seeds and from $0.0128$ to $0.0098$ on S\&P~500 in four of five, and $30\%$ and $51\%$ of top-decile stocks leave the top decile. Neutralizing 10 random anchors or the 10 with the smallest $|A_{i,m}|$ changes RankIC by at most $0.0002$ and moves at most $13.1\%$ of top-decile stocks on average over seeds. The ranking therefore depends on the anchors that the decomposition identifies as the largest contributors.

\paragraph{Idiosyncratic-alpha audit.}
Exactness of Eqs.~\eqref{eq:factor_anchor_accounting} and~\eqref{eq:prediction_decomposition} holds by construction. 
% The substantive risk is instead that the alpha branch, not the named component, carries the ranking signal, and the cap $c_\alpha$ does not preclude this: the admissible range $|\alpha_i|<0.06$ amounts to $0.5$--$1.0$ times the cross-sectional standard deviation of the predicted scores, ample room for the branch to reorder stocks. 
% In the trained models, however, the realized mean $|\alpha_i|$ is below $0.03\%$ of the mean magnitude of the systematic component on both markets, and setting $\alpha_i=0$ at inference changes mean test RankIC by less than $4\times10^{-6}$ (Appendix~\ref{app:interpretability-audit}); 
The risk is that the alpha branch carries the ranking signal, which the cap $c_\alpha$ does not preclude. The admissible range $|\alpha_i|<0.06$ equals $0.5$--$1.0$ times the cross-sectional standard deviation of predicted scores, leaving ample room to reorder stocks.
% In trained models, however, realized mean $|\alpha_i|$ stays below $0.03\%$ of the systematic component magnitude, and setting $\alpha_i=0$ at inference changes test RankIC by less than $4\times10^{-6}$ (Appendix~\ref{app:interpretability-audit}).
% This negligible alpha is an empirical outcome of training rather than a design artifact.
% Retraining without the branch nonetheless lowers RankIC from $0.0128$ to $0.0067$ on S\&P~500 and from $0.0773$ to $0.0551$ on CSI~300.
In trained models, however, the mean absolute alpha remains below $0.03\%$ of the mean absolute systematic component, and setting $\alpha_i=0$ at inference changes test RankIC by less than $4\times10^{-6}$ (Appendix~\ref{app:interpretability-audit}). 
The cap alone does not force this negligible inference-time contribution. 
Retraining without the branch nonetheless lowers RankIC from $0.0128$ to $0.0067$ on S\&P~500 and from $0.0773$ to $0.0551$ on CSI~300, indicating that the branch aids training without carrying material ranking signal at inference.

\paragraph{Functional role of balanced OT}
\begin{figure}[t]
  \centering
  \includegraphics[width=\columnwidth]{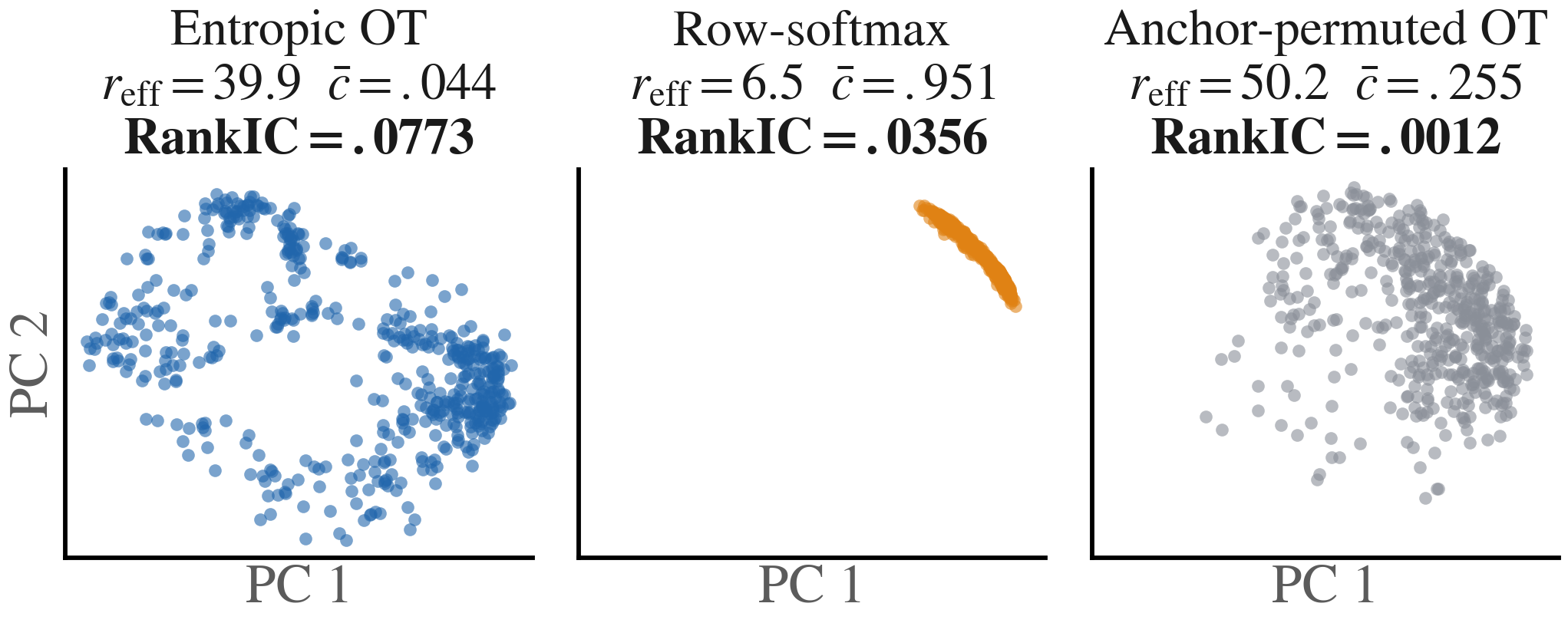}
  \Description{Three panels showing a joint PCA projection of the factor embeddings under balanced optimal transport, an independent softmax, and anchor permutation. Each panel reports the effective rank, the mean pairwise cosine, and the RankIC.}
  \caption{Joint-PCA of the factor bank under three compositions (trained CSI~300 model). Balanced OT (left) stays high-rank and predictive, factor-wise anchor softmax (middle) collapses toward a common direction, and anchor permutation (right) keeps spread but loses meaning. 
   %Panels: effective rank $r_{\mathrm{eff}}$, mean pairwise cosine $\bar{c}$, held-out RankIC.
   }
  \label{fig:ot-geometry}
\end{figure}

% Since the retraining ablation (Table~\ref{tab:ablation}) cannot distinguish a forward-path mechanism from a training-time regularizer, we intervene on $q_{k,m}$ of trained CSI~300 models at inference, holding all parameters fixed. As $q$ enters the loadings directly, degradation is expected, and the evidence lies in the failure pattern (Figure~\ref{fig:ot-geometry}).
% The retraining ablations in Table~\ref{tab:ablation} cannot distinguish a forward-path mechanism from a training-time regularizer, since a retrained model can adapt to whatever composition it is given; this is why the retrained permutation still reaches $0.0630$. We therefore intervene on $q_{k,m}$ of trained CSI~300 models at inference, holding all parameters fixed.
% We summarize each factor bank by its effective rank $r_{\mathrm{eff}}$---the entropy-based participation number of the factor covariance spectrum---and the mean pairwise cosine $\bar{c}$ between factors. 
%
Because retrained models adapt to alternative compositions, Table~\ref{tab:ablation} cannot isolate forward-path mechanisms from training-time regularization.
We therefore intervene on $q_{k,m}$ in trained CSI~300 models at inference while holding parameters fixed. We summarize the factor bank, the set of normalized factor embeddings $\bar{b}_k\propto\sum_m q_{k,m}b_m$, by its effective rank $r_{\mathrm{eff}}$, defined as the exponential entropy of its normalized singular values, and by its mean pairwise cosine $\bar{c}$.
Figure~\ref{fig:ot-geometry} shows the factor bank under each composition.
An independent softmax over anchors for each factor reduces RankIC from $0.0773$ to $0.0356$ while collapsing $r_{\mathrm{eff}}$ from $39.9$ to $6.5$ and raising $\bar{c}$ from $0.044$ to $0.951$. Permuting anchor identities instead preserves a non-collapsed geometry ($r_{\mathrm{eff}}{=}50.2$, $\bar{c}{=}0.255$), yet reduces RankIC to $0.0012$. 
The balanced marginals thus appear to mitigate factor collapse, while prediction relies primarily on anchor identity.
We do not claim that OT improves semantic alignment. That question is assessed by the state-agreement audit.

\subsection{Outcome-Linked Case Study}
\begin{figure}[t]
    \centering
    \includegraphics[width=\columnwidth]{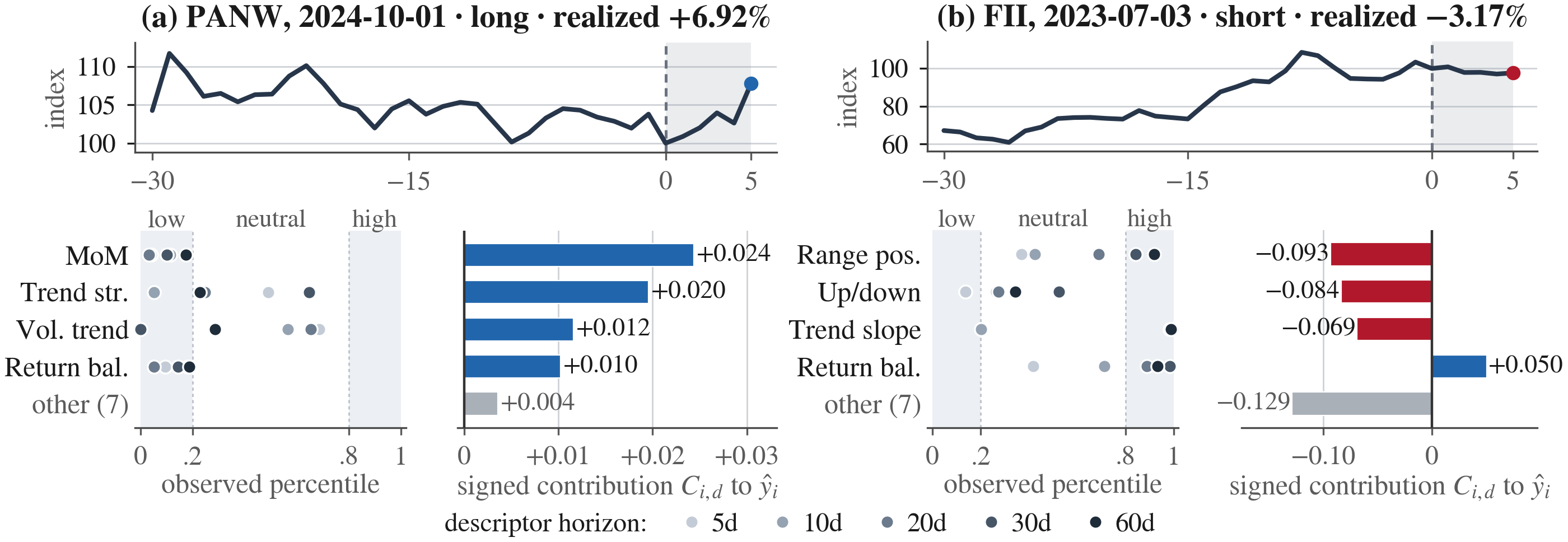}
    \Description{Two cases, PANW and FII. Each shows a price line around the forecast date, dots marking the observed percentiles of four descriptors at five horizons across low, neutral, and high regions, and horizontal bars giving the signed contribution of each descriptor to the score.}
    \caption{Explanations for one long (PANW) and one short (FII) forecast, showing price around the forecast date (dashed) and the four largest signed descriptor contributions with each descriptor's observed percentiles at the five horizons.}
    \label{fig:case_study}
\end{figure}
Figure~\ref{fig:case_study} traces one long and one short forecast using the same named quantities that compute the score, aggregated per descriptor as $C_{i,d}=\sum_{m:\operatorname{desc}(m)=d}A_{i,m}$.
The two stocks are the highest- and lowest-scoring names on the first test date of a quarter and serve as qualitative illustrations, not aggregate evidence.
Reading these cases requires one distinction. The state label and the contribution sign answer different questions.
The state label describes the observed regime.
The contribution sign, by Eq.~\eqref{eq:factor_anchor_accounting}, is determined by the alignment $z_{i,m}$ together with the $\lambda$-weighted composition mass on that anchor, and therefore reflects what the model has learned about that state.
Since anchors encode states rather than directions of favorability (Section~\ref{sec:anchor_dictionary}), a positive contribution from low-momentum anchors is a reversal signal, not a claim of strong momentum.

\paragraph{PANW, October 1, 2024.}
PANW is in the low-momentum state at all five horizons (percentiles $0.034$--$0.174$) with negative high-minus-low alignments, matching the observed input.
The $\lambda$-weighted composition mass on the low-momentum anchors is positive on that date, so these anchors contribute $+0.0181$ of the $+0.0244$ momentum total. The factor contributing most to the long score has three highest-mass anchors, all low-momentum (combined mass $0.6237$), and their positive contribution on that date is a reversal signal.
Trend strength ($+0.0195$) and volume trend ($+0.0116$) follow, and PANW realizes $+6.92\%$ over five days.

\paragraph{FII, July 3, 2023.}
FII shows the opposite regime, with range-position percentiles of $0.843$ and $0.920$ at 30 and 60 sessions, trend slope in the top quintile at four of five horizons, and positive alignments.
The $\lambda$-weighted mass on these high-state anchors is negative on that date, so range position contributes $-0.0931$, up/down balance $-0.0837$, and trend slope $-0.0689$, producing a short forecast.
In the CSI~300 model, the factor that contributes most to this short score places $0.63$ of its mass on three high trend-slope anchors.
FII realizes $-3.17\%$.

In the S\&P~500 model of the PANW case, the ten factors with the largest mean absolute contributions, averaged over all stocks and dates in the test period, each have three highest-mass anchors that share the same descriptor and state. The first is a low trend-slope factor whose top three anchors hold $0.64$ of its mass, and the second a low-momentum factor with $0.62$, about 35 times the $0.018$ that any three anchors would receive under uniform mass.
Beyond these two cases, Appendix~\ref{app:incorrect-cases} reports incorrect forecasts whose state descriptions remain aligned with the observed inputs, separating explanation validity from predictive correctness.

%%%%%%%%%%%%%%%%%%%%%%%%%%

\section{Conclusion and Limitations}
We introduced LEXICON, a factor model in which financial concepts directly participate in prediction. Balanced Optimal Transport composes frozen, observable-state anchors into factors, and the same compositions construct stock-specific loadings.
This design allows every systematic prediction to be decomposed exactly into factor- and anchor-level contributions. 
Using the same anchor vocabulary, LEXICON achieves the highest mean RankIC among compared methods on CSI~300 and S\&P~500 alongside the highest annualized return and Sharpe ratio.
Inference-time interventions show that balanced OT prevents factor collapse and that predictions depend on the learned anchor identities.
LEXICON does not provide causal explanations. 
Interpretation is limited to the predefined anchor vocabulary, the idiosyncratic alpha remains uninterpreted, and state agreement at ungrounded horizons varies across anchor families. 
Even with these limitations, LEXICON provides a direct and verifiable account of how named financial states contribute to each prediction.

%\newpage

\begin{acks}
This work was supported by the National Research Foundation of Korea (NRF) grant funded by the Korea government (MSIT, Ministry of Science and ICT) (No. RS-2026-25487692) and the Institute of Information \& Communications Technology Planning \& Evaluation (IITP) grant funded by the Korea government (MSIT) (No. RS-2026-25548925).
\end{acks}


\bibliographystyle{ACM-Reference-Format}
\bibliography{refs}

@inproceedings{zeng2023transformers,
  title={Are transformers effective for time series forecasting?},
  author={Zeng, Ailing and Chen, Muxi and Zhang, Lei and Xu, Qiang},
  booktitle={Proceedings of the AAAI conference on artificial intelligence},
  volume={37},
  number={9},
  pages={11121--11128},
  year={2023}
}

@inproceedings{duan2025factorgcl,
  title={FactorGCL: A Hypergraph-Based Factor Model with Temporal Residual Contrastive Learning for Stock Returns Prediction},
  author={Duan, Yitong and Wang, Weiran and Li, Jian},
  booktitle={Proceedings of the AAAI Conference on Artificial Intelligence},
  volume={39},
  number={1},
  pages={173--181},
  year={2025}
}

@inproceedings{yoo2021accurate,
  title={Accurate multivariate stock movement prediction via data-axis transformer with multi-level contexts},
  author={Yoo, Jaemin and Soun, Yejun and Park, Yong-chan and Kang, U},
  booktitle={Proceedings of the 27th ACM SIGKDD Conference on Knowledge Discovery \& Data Mining},
  pages={2037--2045},
  year={2021}
}

@inproceedings{cao2024matcc,
  title={Matcc: A novel approach for robust stock price prediction incorporating market trends and cross-time correlations},
  author={Cao, Zhiyuan and Xu, Jiayu and Dong, Chengqi and Yu, Peiwen and Bai, Tian},
  booktitle={Proceedings of the 33rd ACM International Conference on Information and Knowledge Management},
  pages={187--196},
  year={2024}
}

@inproceedings{duan2022factorvae,
  title={Factorvae: A probabilistic dynamic factor model based on variational autoencoder for predicting cross-sectional stock returns},
  author={Duan, Yitong and Wang, Lei and Zhang, Qizhong and Li, Jian},
  booktitle={Proceedings of the AAAI conference on artificial intelligence},
  volume={36},
  number={4},
  pages={4468--4476},
  year={2022}
}

@article{kim2025factorvqvae,
  title={FactorVQVAE: Discrete latent factor model via Vector Quantized Variational Autoencoder},
  author={Kim, Namhyoung and Ock, Seung Eun and Song, Jae Wook},
  journal={Knowledge-Based Systems},
  volume={318},
  pages={113460},
  year={2025},
  publisher={Elsevier}
}

@article{shazeer2017outrageously,
  title={Outrageously large neural networks: The sparsely-gated mixture-of-experts layer},
  author={Shazeer, Noam and Mirhoseini, Azalia and Maziarz, Krzysztof and Davis, Andy and Le, Quoc and Hinton, Geoffrey and Dean, Jeff},
  journal={arXiv preprint arXiv:1701.06538},
  year={2017}
}

@article{van2017neural,
  title={Neural discrete representation learning},
  author={Van Den Oord, Aaron and Vinyals, Oriol and others},
  journal={Advances in neural information processing systems},
  volume={30},
  year={2017}
}

@article{devlin2018bert,
  title={Bert: Pre-training of deep bidirectional transformers for language understanding},
  author={Devlin, Jacob and Chang, Ming-Wei and Lee, Kenton and Toutanova, Kristina},
  journal={arXiv preprint arXiv:1810.04805},
  year={2018}
}

@article{vaswani2017attention,
  title={Attention is all you need},
  author={Vaswani, Ashish and Shazeer, Noam and Parmar, Niki and Uszkoreit, Jakob and Jones, Llion and Gomez, Aidan N and Kaiser, {\L}ukasz and Polosukhin, Illia},
  journal={Advances in neural information processing systems},
  volume={30},
  year={2017}
}

@article{gu2021autoencoder,
  title={Autoencoder asset pricing models},
  author={Gu, Shihao and Kelly, Bryan and Xiu, Dacheng},
  journal={Journal of Econometrics},
  volume={222},
  number={1},
  pages={429--450},
  year={2021},
  publisher={Elsevier}
}

@article{sharpe1964capital,
  title={Capital asset prices: A theory of market equilibrium under conditions of risk},
  author={Sharpe, William F},
  journal={The journal of finance},
  volume={19},
  number={3},
  pages={425--442},
  year={1964},
  publisher={Wiley Online Library}
}

@inproceedings{chen2016xgboost,
  title={Xgboost: A scalable tree boosting system},
  author={Chen, Tianqi and Guestrin, Carlos},
  booktitle={Proceedings of the 22nd acm sigkdd international conference on knowledge discovery and data mining},
  pages={785--794},
  year={2016}
}

@article{fama1992cross,
  title={The cross-section of expected stock returns},
  author={Fama, Eugene F and French, Kenneth R},
  journal={the Journal of Finance},
  volume={47},
  number={2},
  pages={427--465},
  year={1992},
  publisher={Wiley Online Library}
}

@article{fama2015five,
  title={A five-factor asset pricing model},
  author={Fama, Eugene F and French, Kenneth R},
  journal={Journal of financial economics},
  volume={116},
  number={1},
  pages={1--22},
  year={2015},
  publisher={Elsevier}
}

@article{fama1993common,
  title={Common risk factors in the returns on stocks and bonds},
  author={Fama, Eugene F and French, Kenneth R},
  journal={Journal of financial economics},
  volume={33},
  number={1},
  pages={3--56},
  year={1993},
  publisher={Elsevier}
}

@article{velivckovic2017graph,
  title={Graph attention networks},
  author={Veli{\v{c}}kovi{\'c}, Petar and Cucurull, Guillem and Casanova, Arantxa and Romero, Adriana and Lio, Pietro and Bengio, Yoshua},
  journal={arXiv preprint arXiv:1710.10903},
  year={2017}
}

@article{yang2020qlib,
  title={Qlib: An ai-oriented quantitative investment platform},
  author={Yang, Xiao and Liu, Weiqing and Zhou, Dong and Bian, Jiang and Liu, Tie-Yan},
  journal={arXiv preprint arXiv:2009.11189},
  year={2020}
}

@inproceedings{li2024master,
  title={Master: Market-guided stock transformer for stock price forecasting},
  author={Li, Tong and Liu, Zhaoyang and Shen, Yanyan and Wang, Xue and Chen, Haokun and Huang, Sen},
  booktitle={Proceedings of the AAAI Conference on Artificial Intelligence},
  volume={38},
  number={1},
  pages={162--170},
  year={2024}
}

@article{paszke2019pytorch,
  title={Pytorch: An imperative style, high-performance deep learning library},
  author={Paszke, Adam and Gross, Sam and Massa, Francisco and Lerer, Adam and Bradbury, James and Chanan, Gregory and Killeen, Trevor and Lin, Zeming and Gimelshein, Natalia and Antiga, Luca and others},
  journal={Advances in neural information processing systems},
  volume={32},
  year={2019}
}

@article{loshchilov2017decoupled,
  title={Decoupled weight decay regularization},
  author={Loshchilov, Ilya and Hutter, Frank},
  journal={arXiv preprint arXiv:1711.05101},
  year={2017}
}

@article{israel2020can,
  title={Can Machines' Learn'Finance?},
  author={Israel, Ronen and Kelly, Bryan T and Moskowitz, Tobias J},
  journal={Journal of Investment Management},
  year={2020}
}

@article{zhang2025major,
  title={Major issues in high-frequency financial data analysis: A survey of solutions},
  author={Zhang, Lu and Hua, Lei},
  journal={Mathematics},
  volume={13},
  number={3},
  pages={347},
  year={2025},
  publisher={MDPI}
}

@article{gu2020empirical,
  title={Empirical asset pricing via machine learning},
  author={Gu, Shihao and Kelly, Bryan and Xiu, Dacheng},
  journal={The Review of Financial Studies},
  volume={33},
  number={5},
  pages={2223--2273},
  year={2020},
  publisher={Oxford University Press}
}

@article{liu2023itransformer,
  title={itransformer: Inverted transformers are effective for time series forecasting},
  author={Liu, Yong and Hu, Tengge and Zhang, Haoran and Wu, Haixu and Wang, Shiyu and Ma, Lintao and Long, Mingsheng},
  journal={arXiv preprint arXiv:2310.06625},
  year={2023}
}

@article{rudin2019stop,
  title={Stop explaining black box machine learning models for high stakes decisions and use interpretable models instead},
  author={Rudin, Cynthia},
  journal={Nature machine intelligence},
  volume={1},
  number={5},
  pages={206--215},
  year={2019},
  publisher={Nature Publishing Group UK London}
}

@article{kantorovitch1958translocation,
  title={On the translocation of masses},
  author={Kantorovitch, Leonid},
  journal={Management science},
  volume={5},
  number={1},
  pages={1--4},
  year={1958},
  publisher={INFORMS}
}

@inproceedings{liang2025towards,
  title={Towards Improved Text-Aligned Codebook Learning: Multi-Hierarchical Codebook-Text Alignment with Long Text},
  author={Liang, Guotao and Zhang, Baoquan and Wen, Zhiyuan and Zhao, Junteng and Ye, Yunming and Ye, Kola and He, Yao},
  booktitle={Proceedings of the Computer Vision and Pattern Recognition Conference},
  pages={4060--4069},
  year={2025}
}

@article{liang2024lg,
  title={Lg-vq: Language-guided codebook learning},
  author={Liang, Guotao and Zhang, Baoquan and Wang, Yaowei and Li, Xutao and Ye, Yunming and Wang, Huaibin and Luo, Chuyao and Ye, Kola and others},
  journal={arXiv preprint arXiv:2405.14206},
  year={2024}
}

@article{cuturi2013sinkhorn,
  title={Sinkhorn distances: Lightspeed computation of optimal transport},
  author={Cuturi, Marco},
  journal={Advances in neural information processing systems},
  volume={26},
  year={2013}
}

@inproceedings{radford2021learning,
  title={Learning transferable visual models from natural language supervision},
  author={Radford, Alec and Kim, Jong Wook and Hallacy, Chris and Ramesh, Aditya and Goh, Gabriel and Agarwal, Sandhini and Sastry, Girish and Askell, Amanda and Mishkin, Pamela and Clark, Jack and others},
  booktitle={International conference on machine learning},
  pages={8748--8763},
  year={2021},
  organization={PmLR}
}

@article{lundberg2017unified,
  title={A unified approach to interpreting model predictions},
  author={Lundberg, Scott M and Lee, Su-In},
  journal={Advances in neural information processing systems},
  volume={30},
  year={2017}
}

@inproceedings{sundararajan2017axiomatic,
  title={Axiomatic attribution for deep networks},
  author={Sundararajan, Mukund and Taly, Ankur and Yan, Qiqi},
  booktitle={International conference on machine learning},
  pages={3319--3328},
  year={2017},
  organization={PMLR}
}

@article{alvarez2018towards,
  title={Towards robust interpretability with self-explaining neural networks},
  author={Alvarez Melis, David and Jaakkola, Tommi},
  journal={Advances in neural information processing systems},
  volume={31},
  year={2018}
}

@inproceedings{koh2020concept,
  title={Concept bottleneck models},
  author={Koh, Pang Wei and Nguyen, Thao and Tang, Yew Siang and Mussmann, Stephen and Pierson, Emma and Kim, Been and Liang, Percy},
  booktitle={International conference on machine learning},
  pages={5338--5348},
  year={2020},
  organization={PMLR}
}

@article{zarlenga2022concept,
  title={Concept embedding models: Beyond the accuracy-explainability trade-off},
  author={Zarlenga, Mateo Espinosa and Barbiero, Pietro and Ciravegna, Gabriele and Marra, Giuseppe and Giannini, Francesco and Diligenti, Michelangelo and Shams, Zohreh and Precioso, Frederic and Melacci, Stefano and Weller, Adrian and others},
  journal={arXiv preprint arXiv:2209.09056},
  year={2022}
}

@inproceedings{alvarez2018gromov,
  title={Gromov-Wasserstein alignment of word embedding spaces},
  author={Alvarez-Melis, David and Jaakkola, Tommi},
  booktitle={Proceedings of the 2018 conference on empirical methods in natural language processing},
  pages={1881--1890},
  year={2018}
}

@article{kim2026vector,
  title={Vector-Quantized Discrete Latent Factors Meet Financial Priors: Dynamic Cross-Sectional Stock Ranking Prediction for Portfolio Construction},
  author={Kim, Namhyoung and Song, Jae Wook},
  journal={arXiv preprint arXiv:2605.13407},
  year={2026}
}

@inproceedings{reimers2019sentence,
  title={Sentence-bert: Sentence embeddings using siamese bert-networks},
  author={Reimers, Nils and Gurevych, Iryna},
  booktitle={Proceedings of the 2019 conference on empirical methods in natural language processing and the 9th international joint conference on natural language processing (EMNLP-IJCNLP)},
  pages={3982--3992},
  year={2019}
}

@article{ke2017lightgbm,
  title={Lightgbm: A highly efficient gradient boosting decision tree},
  author={Ke, Guolin and Meng, Qi and Finley, Thomas and Wang, Taifeng and Chen, Wei and Ma, Weidong and Ye, Qiwei and Liu, Tie-Yan},
  journal={Advances in neural information processing systems},
  volume={30},
  year={2017}
}

@inproceedings{ribeiro2016should,
  title={" Why should i trust you?" Explaining the predictions of any classifier},
  author={Ribeiro, Marco Tulio and Singh, Sameer and Guestrin, Carlos},
  booktitle={Proceedings of the 22nd ACM SIGKDD international conference on knowledge discovery and data mining},
  pages={1135--1144},
  year={2016}
}

\appendix

% % Re-define
% \counterwithin*{equation}{section}
% \renewcommand\theequation{\thesection.\arabic{equation}}
% \counterwithin*{figure}{section}
% \renewcommand\thefigure{\thesection.\arabic{figure}}
% \counterwithin*{table}{section}
% \renewcommand\thetable{\thesection.\arabic{table}}
% \counterwithin*{algorithm}{section}
% \renewcommand\thealgorithm{\thesection.\arabic{algorithm}}

% \twocolumn[
%   \begin{center}
%     \Huge \bf Technical Appendix of \textit{LEXICON: Making Factors Talk with Language-Grounded Anchors in Stock Return Prediction}
%   %\bigskip
%   \vspace{9mm}
%   \end{center}
% ]
% \normalsize

\section*{Appendix}

% % Appendix 완료 후 수정 보완
% This appendix provides detailed descriptions of LEXICON. The goal is to complement the main text by making all modeling choices explicit and reproducible. 

\section{Anchor Dictionary Inventory}
\label{app:anchor_inventory}
\begin{table*}[t]
\centering
\caption{The eleven descriptors of the anchor dictionary. Each descriptor is instantiated at horizons $h\in\{5,10,20,30,60\}$ sessions with three cross-sectional states (Eq.~\eqref{eq:anchor_state}, $\theta=0.2$).}
\label{tab:anchor-inventory}
\footnotesize
\begin{tabular}{@{}llcp{4.2cm}p{4.6cm}@{}}
\toprule
Descriptor & Observable $\phi_f$ (Qlib \texttt{Alpha158}) & Sign & Low state & High state \\
\midrule
Momentum & $\mathrm{ROC}_h=\mathrm{Ref}(c,h)/c$ & $-$ & weak or negative trailing momentum & strong positive trailing momentum \\
Realized volatility & $\mathrm{STD}_h=\mathrm{Std}(c,h)/c$ & $+$ & subdued price fluctuations & elevated price fluctuations and risk \\
Trend slope & $\mathrm{BETA}_h=\mathrm{Slope}(c,h)/c$ & $+$ & a downward price trend & an upward price trend \\
Trend strength & $\mathrm{RSQR}_h=R^2$ of linear close--time fit & $+$ & a weak and irregular trend & a strong and persistent trend \\
Range position & $\mathrm{RSV}_h=\frac{c-\mathrm{Min}(l,h)}{\mathrm{Max}(u,h)-\mathrm{Min}(l,h)}$ & $+$ & a price near the bottom of its recent range & a price near the top of its recent range \\
Up/down balance & $\mathrm{CNTD}_h$: up-day minus down-day fraction & $+$ & more down days than up days & more up days than down days \\
Return balance & $\mathrm{SUMD}_h=\frac{\sum\text{gains}-\sum\text{losses}}{\sum|\Delta c|}$ & $+$ & negative price changes dominating & positive price changes dominating \\
Relative volume & $\mathrm{VMA}_h=\mathrm{Mean}(v,h)/v$ & $-$ & unusually low current trading volume & unusually high current trading volume \\
Volume variability & $\mathrm{VSTD}_h=\mathrm{Std}(v,h)/v$ & $+$ & stable trading volume & highly variable trading volume \\
Volume trend & $\mathrm{VSUMD}_h$: volume analogue of $\mathrm{SUMD}_h$ & $+$ & a weakening volume trend & a strengthening volume trend \\
Price--volume confirmation & $\mathrm{CORD}_h=\mathrm{Corr}(c_t/c_{t-1},\log(1{+}v_t/v_{t-1}))$ & $+$ & price changes opposed by volume changes & price changes confirmed by volume changes \\
\bottomrule
\end{tabular}
\end{table*}

Table~\ref{tab:anchor-inventory} lists each descriptor with its deterministic observable $\phi_f$ and the low- and high-state clauses used to verbalize the anchors. The neutral clause follows the same pattern (e.g., ``moderate trailing momentum''). 
Every observable is a standard \texttt{Alpha158} characteristic of the stock's own trailing window, so each anchor state is computable at prediction time from the model input alone. The sign column gives the orientation applied to the raw Qlib feature so that larger $\phi_f$ always corresponds to the high state of the named quantity. Qlib's $\mathrm{ROC}_h$ and $\mathrm{VMA}_h$ are inverted ratios and are therefore negated. The grounded set $\mathcal{F}_{\mathrm{g}}$ of Section~\ref{sec:grounded_encoder} contains the 10-, 20-, and 60-session families of all eleven descriptors ($|\mathcal{F}_{\mathrm{g}}|=33$). The 5- and 30-session families receive no grounding supervision and are reserved for the state-agreement audit (Appendix~\ref{app:interpretability-audit}).

\subsection{Anchor sentences}
Each anchor sentence combines the descriptor, a horizon phrase, and the state clause of Table~\ref{tab:anchor-inventory}. The horizon phrase gives the exact session count and a distinct semantic time scale, with an immediate one-trading-week reading from the latest 5 sessions, a short tactical two-trading-week reading from the latest 10 sessions, a monthly reading from the latest 20 sessions, an intermediate six-trading-week reading from the latest 30 sessions, and a medium-term one-trading-quarter reading from the latest 60 sessions. Each anchor is rendered in three wording views, a canonical proposition, a training rewording, and an explicit-quantile paraphrase, and Table~\ref{tab:anchor-views} gives the three sentences of the high-state 20-session momentum anchor. Only the canonical proposition and the training rewording are used to fit the SVD basis and construct $B$, so that the basis does not depend on a single sentence template, and the explicit-quantile paraphrase is held out.

\begin{table}[!htbp]
\centering
\caption{The three wording views of the high-state 20-session momentum anchor.}
\label{tab:anchor-views}
\footnotesize
\begin{tabular}{@{}>{\raggedright\arraybackslash}p{\linewidth}@{}}
\toprule
\textit{Canonical proposition} \\
Compared with other stocks on the same date, the stock's trailing momentum has a monthly reading from the latest 20 trading sessions characterized by strong positive trailing momentum. \\
\midrule
\textit{Training rewording} \\
For the one-trading-month horizon of 20 trading sessions, the stock's trailing momentum indicates strong positive trailing momentum relative to same-date peers. \\
\midrule
\textit{Explicit-quantile paraphrase} \\
On the monthly window covering the most recent 20 sessions, the stock's trailing momentum measure falls in the top cross-sectional quintile; relative to same-date peers, this means strong positive trailing momentum. \\
\bottomrule
\end{tabular}
\end{table}

\section{Anchor Compiler}
\label{app:anchor_compiler}
Let $x^{(1)}_{f,s}$ and $x^{(2)}_{f,s}$ denote the $\ell_2$-normalized frozen-encoder embeddings of the canonical proposition and the training rewording of family $f$ in state $s$. 
Stacking both views of all $M=165$ anchors, we fit an uncentered SVD $X=[X^{(1)};X^{(2)}]=U\Sigma V^\top$ and project each view as $\tilde{x}^{(j)}_{f,s}=\operatorname{Norm}(x^{(j)}_{f,s}V_{:,1:d})$ with $d=128$ for $j\in\{1,2\}$, where $\operatorname{Norm}(\cdot)$ denotes $\ell_2$ normalization. No return target enters this step. 

\paragraph{State contrast.}
Let $p=(\theta,1-2\theta,\theta)=(0.2,0.6,0.2)$ denote the state shares. The canonical vectors of family $f$ are centered at their $p$-weighted mean and scaled to unit $p$-weighted mean squared norm,
\begin{equation}
m_f=\sum_{s\in\mathcal{S}}p_s\,\tilde{x}^{(1)}_{f,s},\qquad
w_{f,s}=\frac{\tilde{x}^{(1)}_{f,s}-m_f}{\bigl(\sum_{s'\in\mathcal{S}}p_{s'}\lVert\tilde{x}^{(1)}_{f,s'}-m_f\rVert_2^2\bigr)^{1/2}},
\end{equation}
so that $\sum_s p_s w_{f,s}=0$ and $\sum_s p_s\lVert w_{f,s}\rVert_2^2=1$. Centering leaves only what distinguishes the three states and removes the component they share, which also carries the identity of the family. The three state-contrast vectors of a family therefore span a subspace $\mathcal{W}_f$ of dimension at most two.

\paragraph{Family direction.}
The family direction $\nu_f$ restores this identity. It starts from the $p$-weighted centroid of both views, centered across families,
\begin{equation}
c_f=\sum_{s\in\mathcal{S}}p_s\operatorname{Norm}\bigl(\tilde{x}^{(1)}_{f,s}+\tilde{x}^{(2)}_{f,s}\bigr),\qquad
\bar{c}_f=c_f-\frac{1}{|\mathcal{F}|}\sum_{f'\in\mathcal{F}}c_{f'}.
\end{equation}
We stack the centered centroids as the rows of $\bar{C}$ and write its SVD as $\bar{C}=P\operatorname{diag}(\varsigma)Q^\top$, keeping the singular values above $10^{-5}\varsigma_1$. The centroids are whitened along the retained directions,
\begin{equation}
g_f=Q\operatorname{diag}\bigl(\max(\varsigma,\underline{\varsigma})\bigr)^{-1}Q^\top\bar{c}_f,
\end{equation}
where the maximum is taken elementwise and the floor $\underline{\varsigma}$ is the first quartile of the retained singular values. Starting from $\{g_f\}$, we alternate two projections for 200 iterations. The first removes from each vector its component in $\mathcal{W}_f$. The second subtracts the group mean within each of three family groups, the grounded families and the 5- and 30-session families, so that the vectors of a group sum to zero. A final application of the first projection gives $\nu_f\perp\mathcal{W}_f$, and the result is rescaled so that $|\mathcal{F}|^{-1}\sum_{f}\lVert\nu_f\rVert_2^2=1$.

\paragraph{Anchors.}
The family direction is added to every state of the family:
\begin{equation}
b_{f,s}=w_{f,s}+\gamma \nu_f,\qquad \gamma=0.4.
\end{equation}
Because the three states share $\nu_f$, their differences $b_{f,s}-b_{f,s'}=w_{f,s}-w_{f,s'}$ are unchanged, while $\nu_f$ separates families. Since both components have unit mean squared norm, $\gamma$ is the magnitude of the family component relative to the state contrast.
Stacking the $b_{f,s}$ gives $B\in\mathbb{R}^{165\times 128}$, which is serialized once and held fixed throughout training.

\section{Within-Date Loading Normalization}
\label{app:normalization}
All normalizations are computed within each trading date. The raw alignment $r_{i,m}=\operatorname{cos}(h_i,b_m)$ is standardized across the $N$ stocks,
\begin{equation}
z_{i,m}=\frac{r_{i,m}-\operatorname{Mean}_{j}[r_{j,m}]}{\max(\operatorname{Std}_{j}[r_{j,m}],\epsilon_{\mathrm{cs}})},
\end{equation}
using the population standard deviation. The induced loading $v_{i,k}=\sum_m q_{k,m}z_{i,m}$ is standardized in the same way. Because every column $z_{\cdot,m}$ is centered, $\operatorname{Mean}_j[v_{j,k}]=0$ algebraically (the implementation re-centers for numerical stability), so we obtain, with $\sigma_k=\max(\operatorname{Std}_j[v_{j,k}],\epsilon_{\mathrm{cs}})$, the main-text expression $\beta_{i,k}=v_{i,k}/\sigma_k$ of Eq.~\eqref{eq:factor_exposure}.

\section{Learned Factor Marginal}
\label{app:factor_marginal}
The factor marginal is parameterized by learned logits $\zeta\in\mathbb{R}^{K}$ and a fixed floor parameter $\delta_{\mu}\in[0,1)$:
\begin{equation}
\mu_k=\frac{\delta_{\mu}}{K}+(1-\delta_{\mu})\operatorname{softmax}(\zeta)_k,
\end{equation}
so that $\mu_k\geq\delta_{\mu}/K$ and $\sum_k\mu_k=1$. When $\delta_\mu>0$, the floor prevents arbitrarily small factor masses while allowing unequal shares of the total anchor mass, and $\zeta$ is learned end-to-end through the differentiable Sinkhorn coupling. The marginal affects prediction only through the compositions $q_{k,:}$. When marginal learning is disabled, we use $\mu_k=1/K$.

\section{Evaluation Details}
\label{app:metrics}
Let $t=1,\dots,T$ index test dates, $\hat y_{i,t}$ predicted scores, and $r_{i,t+1:t+H}$ realized $H$-day forward returns ($H{=}5$). Evaluation is strictly out-of-sample. $\mathrm{RankIC}_t$ is the Spearman correlation (average ranks for ties) between $\{\hat y_{i,t}\}_i$ and $\{r_{i,t+1:t+H}\}_i$. RankIC is its mean over dates, and RankICIR is the ratio of that mean to its sample standard deviation over dates (not annualized). Both are computed per seed and averaged over five seeds.

For portfolios, let $R_j$ denote the period-$j$ return, $a{=}252$ the number of periods per year, and $V_j=\prod_{\tau\leq j}(1+R_\tau)$ with $V_0=1$. Then $\mathrm{AR}=V_T^{a/T}-1$, $\mathrm{MDD}=\max_j\!\left(1-V_j/\max_{\tau\leq j}V_\tau\right)$, $\mathrm{Sharpe}=\sqrt{a}\,\mu_R/\sigma_R$ with a zero risk-free rate, and WinRate is the fraction of periods with $R_j>0$.

\paragraph{Point-in-time universe and corporate actions.}
\label{app:data_handling}
Each date uses Qlib's point-in-time constituent intervals, so stocks enter and leave the cross-section with their index membership. Prices exist for $100\%$ (CSI~300) and $99.3\%$ (S\&P~500) of the test-period member stock-days, and prices and features are split- and dividend-adjusted.

\paragraph{Delistings and missing prices.}
The target is $p_{i,t+5}/p_{i,t+1}-1$, and a stock-date missing either endpoint is excluded from RankIC, which affects $0.09\%$ (CSI~300) and $0.14\%$ (S\&P~500) of test targets. Portfolios buy only quoted names, and a held name whose quotes stop is marked at its last price. Writing such positions down by $30\%$ or $100\%$ lowers LEXICON's gross S\&P~500 Sharpe ratio by $0.004$ or $0.015$, and no CSI~300 name's quotes end during the test period.

\paragraph{Turnover and transaction costs.}
\label{app:costs}
Daily one-way turnover of LEXICON, netted across the four overlapping portfolios, is $13.9\%$ on CSI~300 and $13.6\%$ on S\&P~500. At 5~bp per side, the net Sharpe ratio (gross $1.01$ and $0.62$) is $0.84$ on CSI~300, first of 12 models, and $0.44$ on S\&P~500, second after DTML ($0.49$). With a 2.5~bp commission plus China's sell-side stamp duty, the CSI~300 net Sharpe ratio is $0.79$, still first. The mean net return remains positive up to an all-in per-side cost of about 30~bp on CSI~300 and 17~bp on S\&P~500.

%%%%%%%%%% Portfolio %%%%%%%
\paragraph{Suspensions and price limits.}
Forbidding buys at limit-up or in suspension and deferring exits at limit-down or in suspension on CSI~300 blocks $0.3\%$ of intended buys and lowers every model's Sharpe ratio by $0.01$--$0.04$ in the gross, 5~bp, and 10~bp settings, and LEXICON remains first in net Sharpe ratio at 5~bp per side.

\section{Explanation Audit Details}
\label{app:interpretability-audit}

\subsection{State-agreement protocol}
For family $f$ at an ungrounded horizon, the audit score of stock $i$ on date $t$ is $\Delta_{i,f,t} = z_{i,m_{\mathrm{high}}(f),t} - z_{i,m_{\mathrm{low}}(f),t}$, where $z_{i,m,t}$ are the standardized alignments of Section~\ref{sec:prediction_accounting}. 
Labels are the same-date percentiles of the observed characteristic $\phi_f(x_{i,t})$, where $\pi_{i,f,t} \ge 0.8$ are positives, $\pi_{i,f,t} \le 0.2$ are negatives, and the remainder is excluded. 
Raw AUROC is computed per date, averaged over test dates, macro-averaged over the eleven families, and averaged over five seeds. 
For the conditional variant, we regress $\Delta_{i,f,t}$ within each date on the observed percentiles of the same descriptor at the adjacent supervised horizons (10-session for the 5-session audit, 20- and 60-session for the 30-session audit) and use the residual as the audit score.
The adjacent-only baseline applies the same AUROC computation to the fitted values. Its high values (Table~\ref{tab:semantic-audit}, Adj.) quantify how much of the raw AUROC is attributable to the adjacent supervised observables alone, motivating the conditional variant. 
Confidence intervals use a moving-block bootstrap over test dates (block length 30) with seed-level resampling, 4,000 replicates. 
Because the anchor vocabulary is fixed and shared across horizons, this audit measures generalization to families withheld from instance-level supervision, not to unseen financial concepts.

%%%%% 뺄까 말까 
% 안 빼도 될 듯 합니다 - jws
\subsection{Raw-path counterfactual audit}
State agreement is correlational, so we additionally test whether a controlled change in an observable raw-path property moves its corresponding named alignment more than unrelated descriptors. We evaluate the five frozen S\&P~500 checkpoints on every tenth test date (76 dates), selecting 12 stocks per date by outcome-independent, evenly spaced positions in the sorted cross-section. For each stock, symmetric high and low interventions modify one 30-session property. A log-price ramp changes momentum while fixing the event-date price, expanding or contracting demeaned log returns changes realized volatility while preserving the path endpoints, and an exponential volume tilt changes volume trend while preserving mean volume. We recompute all \texttt{Alpha158} expressions, apply the frozen training-period \texttt{RobustZScoreNorm} statistics, and rerun the complete same-date cross-section without updating any parameter. The unmodified reconstruction matches the serialized input to a maximum absolute error of $5.3\times10^{-6}$, and no realized return enters intervention construction or stock selection. For a target descriptor, we measure the high-path minus low-path change in its 30-session high-minus-low alignment, normalized by the baseline cross-sectional standard deviation. Spillover is the mean absolute response of the other ten descriptors, and specificity is the target response minus spillover. Confidence intervals resample seeds and use a moving-block bootstrap over dates (block length 6, 2,000 replicates). Specificity is positive for momentum ($0.357$, 95\% CI $[0.252,0.488]$) and volume trend ($0.506$, $[0.374,0.620]$). Realized volatility moves in the intended direction ($0.360$, $[0.268,0.459]$) but is not descriptor-specific ($-0.086$, $[-0.180,0.012]$).

\subsection{Inference-time alpha audit}
Predictions of the five trained models are recomputed with $\alpha_i=0$ and no parameter change.
Mean test RankIC moves from 0.0128067 to 0.0128071 on the S\&P~500 and from 0.0773181 to 0.0773143 on CSI~300---below $4\times10^{-6}$ in absolute value---so the fitted rankings are effectively preserved by the named path alone. 
This inference-time audit is distinct from the retrained no-alpha result in Section~\ref{sec:interpretability}.

\section{Incorrect-Return Explanation Cases}
\label{app:incorrect-cases}
State agreement and exact accounting do not imply correct forecasts. We inspect two long forecasts with negative realized returns. \textbf{TSLA (Oct.\ 3, 2022)} scores $+0.1059$ yet realizes $-10.62\%$ over five days. Its 10- and 30-session relative-volume percentiles (0.925, 0.917) carry positive alignments, and its 20-session trend-slope (0.081) and 30-session momentum (0.108) percentiles carry negative ones, so all four state readings match the input despite the incorrect forecast. \textbf{Luxshare Precision (Apr.\ 1, 2022)} scores $+0.2119$ yet realizes $-4.43\%$. All five momentum percentiles (0.017--0.064) and the 10-session trend slope (0.040) are low with negative alignments.

\section{Statistical Significance of Ranking Differences}
\label{app:significance}
For each model, we compute daily RankIC separately for each seed and average the resulting daily series across the five seeds. For each baseline, we then form the paired difference $d_t=\mathrm{RankIC}^{\mathrm{LEXICON}}_t-\mathrm{RankIC}^{\mathrm{baseline}}_t$ and test whether its mean is positive using a one-sided intercept test with Newey--West HAC standard errors. 
On CSI~300, LEXICON is significantly better than 9 of 11 baselines at $p<0.05$. The differences against FactorVAE ($p=0.247$) and DTML ($p=0.267$) are not significant. On S\&P~500, only one pairwise difference reaches significance, consistent with the small absolute RankIC levels on this market.
The Newey--West estimator uses a Bartlett kernel with 30 lags, and the conclusions are unchanged for lags 3 to 30. After Holm correction, LEXICON remains significantly better than 8 baselines on CSI~300, FactorVQVAE being the one that drops, with gaps of $+0.013$ to $+0.025$ and one-sided 95\% HAC lower bounds of $+0.006$ to $+0.016$. On S\&P~500, all 11 mean differences favor LEXICON, and none remains significant.

\section{Portfolio-Construction Sensitivity}
\label{app:portfolio_sensitivity}
We vary the portfolio style and tail size of the protocol in Section~\ref{sec:exp_setting}.
For each model and date, we convert the predictions from each of the five seeds into cross-sectional percentile ranks and average the resulting ranks. For a tail fraction $q\in\{5\%,10\%,20\%\}$, the long-only portfolio equally weights stocks in the top $q$, while the long--short portfolio equally weights the top and bottom $q$ with equal notional exposure. A new portfolio is formed each trading day, entered at the close of $t+1$, and exited at the close of $t+5$. Returns from concurrently active formation-date portfolios are averaged each day. All results are reported gross of transaction costs.

\begin{figure}[!htbp]
    \centering
    \includegraphics[width=\linewidth]{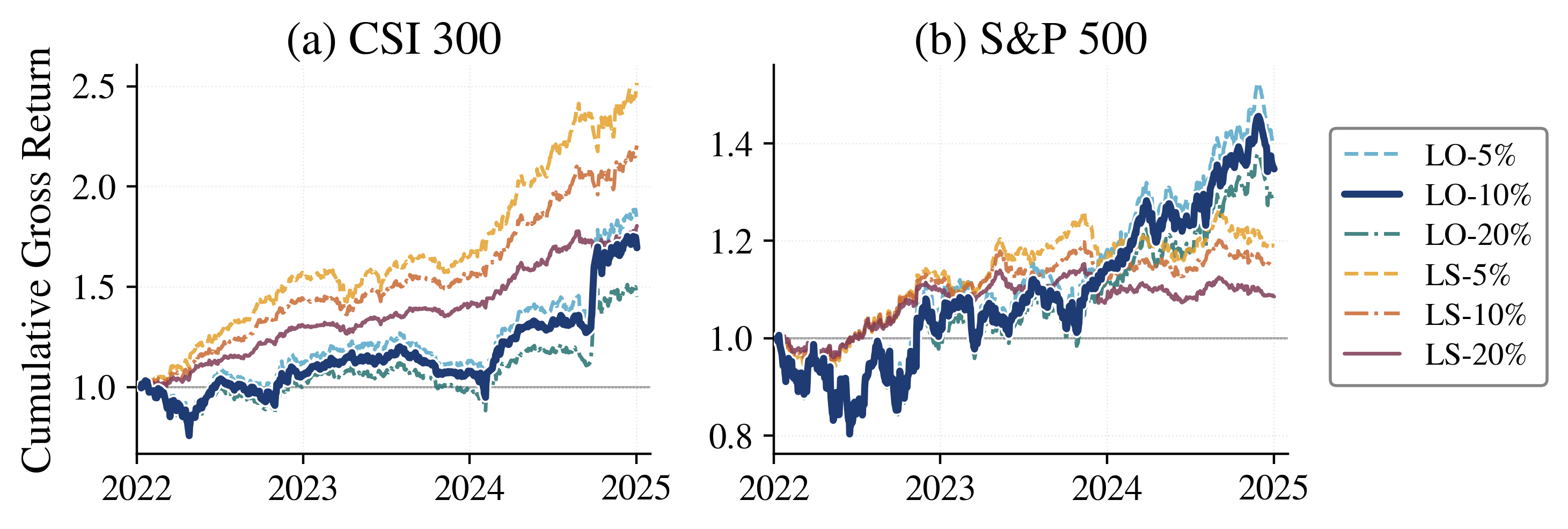}
    \Description{Two line charts of cumulative gross return for long-only and long-short portfolios of LEXICON at three tail fractions, one for CSI 300 and one for S\&P 500.}
    \caption{Portfolio-construction sensitivity of LEXICON on (a)~CSI~300 and (b)~S\&P~500. Curves show cumulative gross returns for long-only (LO) and long--short (LS) portfolios with tail fractions of $5\%$, $10\%$, and $20\%$. The thick LO-$10\%$ curve denotes the main-text specification.}
    \label{fig:portfolio_sensitivity}
\end{figure}

\begin{table}[!htbp]
\centering
\caption{Portfolio-construction sensitivity of LEXICON. Each market cell reports gross annualized return (\%) / Sharpe ratio, followed by their respective ranks among 12 models in parentheses. The bold row is the main-text specification.}
\label{tab:portfolio_sensitivity}
\footnotesize
    \begin{tabular}{llcc}
    \toprule
    Style & Tail & CSI\,300 & S\&P\,500 \\
    \midrule
    Long-only
    & $5\%$
    & $23.40 / 1.092\;(2/3)$
    & $11.84 / 0.663\;(1/1)$ \\
    \textbf{Long-only}
    & $\mathbf{10\%}$
    & $\mathbf{20.21 / 1.012\;(1/1)}$
    & $\mathbf{10.55 / 0.619\;(1/1)}$ \\
    Long-only
    & $20\%$
    & $13.84 / 0.763\;(2/1)$
    & $8.61 / 0.540\;(1/1)$ \\
    \midrule
    Long--short
    & $5\%$
    & $38.01 / 2.542\;(2/3)$
    & $5.97 / 0.729\;(1/1)$ \\
    Long--short
    & $10\%$
    & $31.77 / 2.660\;(1/1)$
    & $4.79 / 0.669\;(1/2)$ \\
    Long--short
    & $20\%$
    & $22.86 / 2.514\;(1/2)$
    & $2.80 / 0.487\;(2/4)$ \\
    \bottomrule
    \end{tabular}
\end{table}

Figure~\ref{fig:portfolio_sensitivity} and Table~\ref{tab:portfolio_sensitivity} report the results. The long-only $10\%$ specification reproduces the portfolio results in Table~\ref{tab:main-flip}. We use this standard decile portfolio in the main text because it avoids short-selling assumptions while maintaining identical construction across markets. Across the six specifications and two markets, LEXICON ranks first in 15 of the 24 annualized-return and Sharpe comparisons and within the top three in 23. The only result outside the top three is the S\&P~500 Sharpe ratio under the long--short $20\%$ specification. Overall, the relative performance remains robust to both the tail fraction and the inclusion of a short leg.

\section{Sentence-Encoder Ablation}
\label{app:encoder}
As in the general-purpose encoder row of Table~\ref{tab:ablation}, we re-embed the identical 165-anchor dictionary with a general-purpose encoder (\texttt{all-MiniLM-L6-v2}) and keep everything else fixed, so only the language embeddings defining the anchors change. Table~\ref{tab:encoder} shows that the finance-domain encoder improves RankIC from 0.0547 to 0.0773 on CSI~300 and from 0.0094 to 0.0128 on S\&P~500, with corresponding RankICIR gains. LEXICON remains predictive under a generic encoder, while the finance-domain embeddings provide a stronger anchor basis.

\begin{table}[!htbp]
\centering
\caption{Effect of the frozen sentence encoder embedding the anchor dictionary, all other components fixed. \textbf{Best} per dataset.}
\label{tab:encoder}
\footnotesize
\begin{tabular}{llcc}
\toprule
Dataset & Encoder & RankIC$\uparrow$ & RankICIR$\uparrow$ \\
\midrule
\multirow{2}{*}{CSI\,300} & MiniLM (general) & 0.0547 & 0.3019 \\
 & FinLang (finance) & \textbf{0.0773} & \textbf{0.4326} \\
\midrule
\multirow{2}{*}{S\&P\,500} & MiniLM (general) & 0.0094 & 0.0568 \\
 & FinLang (finance) & \textbf{0.0128} & \textbf{0.0783} \\
\bottomrule
\end{tabular}
\end{table}

\section{Inference-Time OT Intervention}
\label{app:ot-intervention}
This appendix gives the full results of the intervention in Section~\ref{sec:interpretability}.
Because the retraining ablation in Table~\ref{tab:ablation} cannot separate a forward-path mechanism from training-time regularization---a retrained model adapts to whatever composition it is given---we intervene on the five trained CSI~300 ($K{=}512$) models at inference. All learned parameters, stock representations, latent factors, and idiosyncratic alphas are held fixed, and only $q_{k,m}$ is replaced by (i) an independent softmax over anchors for each factor using the same learned affinities, which removes the balanced marginals, or (ii) an anchor permutation of the OT composition, which preserves weights and marginals but breaks anchor identity. 
For structural statistics we use $\bar{b}_k=\operatorname{Norm}(\sum_m q_{k,m}\,b_m)$. Effective rank is the exponential entropy of the normalized singular values of $\{\bar{b}_k\}$, and pairwise cosine is the mean similarity between distinct $\bar{b}_k$.

Table~\ref{tab:ot-intervention} shows that factor-wise anchor softmax collapses the factors to near-collinearity (effective rank $39.91\rightarrow6.45$, cosine $0.044\rightarrow0.951$) and lowers RankIC to $0.0356$, whereas anchor permutation preserves a non-collapsed geometry (rank $50.24$) yet makes the scores uncorrelated with the originals and lowers RankIC to $0.0012$. Balanced marginals therefore prevent the compositions from collapsing onto nearly identical anchor mixtures, while prediction rests on the learned anchor identities. These interventions do not establish that OT is the unique admissible composition rule or that every factor carries a standalone causal interpretation.

\begin{table}[!htbp]
\centering
\caption{Inference-time OT intervention on the five trained CSI~300 ($K{=}512$) models, where only $q_{k,m}$ is changed. RankIC and score correlation to the original composition are mean $\pm$ std over seeds, and structural statistics are seed means.}
\label{tab:ot-intervention}
\resizebox{\columnwidth}{!}{%
    \begin{tabular}{lcccc}
    \toprule
    Composition & Test RankIC & Score corr. & Eff.\ rank & Pairwise cos. \\
    \midrule
    Entropic OT & $0.0773\pm0.0077$ & $1.000\pm0.000$ & 39.91 & 0.044 \\
    Factor-wise softmax & $0.0356\pm0.0349$ & $0.558\pm0.374$ & 6.45 & 0.951 \\
    Anchor-permuted OT & $0.0012\pm0.0538$ & $0.004\pm0.541$ & 50.24 & 0.255 \\
    \bottomrule
    \end{tabular}%
}
\end{table}

\section{Anchor-Observable Baselines}
\label{app:anchor-baselines}
Since every anchor state is a deterministic function of the \texttt{Alpha158} inputs, LEXICON's gains could in principle reflect a nonlinear recombination of the anchor observables. We therefore fit Ridge and LightGBM~\cite{ke2017lightgbm} predictors on three input sets---the 55 family observables, the 165 discretized state indicators, and the full 158 features---evaluated on exactly the same stock-dates as LEXICON. Hyperparameters are selected on the validation split. Table~\ref{tab:anchor-baselines} reports the results behind the feature-recombination controls of Section~\ref{sec:ablation}. LEXICON exceeds the strongest observable baseline by 43\% on CSI~300 ($0.0773$ vs.\ $0.0542$) and 54\% on S\&P~500 ($0.0128$ vs.\ $0.0083$), so the encoder and OT composition capture structure beyond nonlinear combinations of the observables. The 165 discrete state indicators---a concept-bottleneck-style reference that predicts directly from the concept states---are the weakest input, indicating that the anchor labels alone carry limited signal and that the learned continuous alignments contribute. The 55 observables perform on par with the full 158 features, so LEXICON's advantage does not stem from access to a wider feature set, and the parity also supports the dictionary's coverage of the informative characteristics.

\begin{table}[!htbp]
    \centering
    \caption{Interpretable baselines on the anchor observables (test RankIC, identical
    stock-dates as Table~\ref{tab:main-flip}). LightGBM values are five-seed means
    (dispersion $\leq 0.0015$ throughout), and ridge fits are deterministic.}
    \label{tab:anchor-baselines}
    \footnotesize
    \begin{tabular}{lcccc}
        \toprule
        & \multicolumn{2}{c}{CSI\,300} & \multicolumn{2}{c}{S\&P\,500} \\
        \cmidrule(lr){2-3}\cmidrule(lr){4-5}
        Input & Ridge & LightGBM & Ridge & LightGBM \\
        \midrule
        55 observables       & 0.0471 & 0.0536 & 0.0077 & 0.0083 \\
        165 state indicators & 0.0333 & 0.0346 & 0.0046 & 0.0057 \\
        158 features         & 0.0503 & 0.0542 & 0.0068 & 0.0081 \\
        \midrule
        \textbf{LEXICON} (sequence)
            & \multicolumn{2}{c}{\textbf{0.0773}}
            & \multicolumn{2}{c}{\textbf{0.0128}} \\
        \bottomrule
    \end{tabular}
\end{table}

\end{document}